\documentclass{minimal}
\makeatletter

\RequirePackage{graphicx}

\setkeys{Gin}{draft=false}

\RequirePackage{xcolor}
\RequirePackage{url}
\usepackage[american]{babel}

\definecolor{ltgray}{cmyk}{.12,0,0,.3}

\RequirePackage{lineno}
\advance\linenumbersep 12pt

\RequirePackage{indentfirst}

\RequirePackage{ragged2e}
\advance\RaggedRightRightskip 24pt
\RaggedRight

\RequirePackage{rotating}
\newif\ifturnofflinenums
\let\savesidewaystable\sidewaystable
\let\savesidewaysfigure\sidewaysfigure
\def\sidewaystable{\turnofflinenumstrue\savesidewaystable\centering}
\def\sidewaysfigure{\turnofflinenumstrue\savesidewaysfigure\centering}

\advance\voffset-.25in

\advance\hoffset.35in

\skip\footins 24pt plus .1pt minus .1pt

\skip\@mpfootins = \skip\footins

\@twosidetrue

\@mparswitchtrue

\@twocolumnfalse

\newif\if@openbib
\@openbibfalse

\newif\if@openright
\newif\if@mainmatter
\newif\if@restonecol
\newif\if@titlepage
\newif\ifdraft
\newif\ifnumlines

\newcommand{\figurename}{Figure}
\newcommand{\tablename}{Table}

\ifnumlines
\linenumbers*[1]
\fi

\newcount\draftskip
\newcommand{\@ptsize}{}

\renewcommand\normalsize{%
\ifdraft
   \@setfontsize\normalsize\@xpt{\draftskip}
\else
   \@setfontsize\normalsize\@xpt{12}
\fi
   \abovedisplayskip 10\p@ \@plus2\p@ \@minus5\p@
   \abovedisplayshortskip \z@ \@plus3\p@
   \belowdisplayshortskip 6\p@ \@plus3\p@ \@minus3\p@
   \belowdisplayskip \abovedisplayskip
   \let\@listi\@listI}
\normalsize

\newcommand\bignormalsize{\@setfontsize\bignormalsize{10.5pt}{12}}

\newcommand\small{%
\ifdraft
   \@setfontsize\small\@ixpt{\draftskip}%
\else
   \@setfontsize\small\@ixpt{14}%
\fi
   \abovedisplayskip 8.5\p@ \@plus3\p@ \@minus4\p@
   \abovedisplayshortskip \z@ \@plus2\p@
   \belowdisplayshortskip 4\p@ \@plus2\p@ \@minus2\p@
   \def\@listi{\leftmargin\leftmargini
               \topsep 4\p@ \@plus2\p@ \@minus2\p@
               \parsep 2\p@ \@plus\p@ \@minus\p@
               \itemsep \parsep}%
   \belowdisplayskip \abovedisplayskip
}

\newcommand\footnotesize{%
\ifdraft
   \@setfontsize\footnotesize\@viiipt{\draftskip}%
\else
   \@setfontsize\footnotesize\@viiipt{12}%
\fi
   \abovedisplayskip 6\p@ \@plus2\p@ \@minus4\p@
   \abovedisplayshortskip \z@ \@plus\p@
   \belowdisplayshortskip 3\p@ \@plus\p@ \@minus2\p@
   \def\@listi{\leftmargin\leftmargini
               \topsep 3\p@ \@plus\p@ \@minus\p@
               \parsep 2\p@ \@plus\p@ \@minus\p@
               \itemsep \parsep}%
   \belowdisplayskip \abovedisplayskip
}

\newcommand\scriptsize{\@setfontsize\scriptsize\@viipt\@viiipt}
\newcommand\tiny{\@setfontsize\tiny\@vpt\@vipt}
\newcommand\large{\ifdraft
\@setfontsize\large\@xiipt{\draftskip}
\else
\@setfontsize\large\@xiipt{14}
\fi
}

\newcommand\Large{\ifdraft
\@setfontsize\Large\@xivpt{\draftskip}
\else
\@setfontsize\Large\@xivpt{18}
\fi}

\newcommand\LARGE{\@setfontsize\LARGE\@xviipt{22}}
\newcommand\huge{\@setfontsize\huge\@xxpt{25}}
\newcommand\Huge{\@setfontsize\Huge\@xxvpt{30}}

\DeclareOldFontCommand{\rm}{\normalfont\rmfamily}{\mathrm}
\DeclareOldFontCommand{\sf}{\normalfont\sffamily}{\mathsf}
\DeclareOldFontCommand{\tt}{\normalfont\ttfamily}{\mathtt}
\DeclareOldFontCommand{\bf}{\normalfont\bfseries}{\mathbf}
\DeclareOldFontCommand{\it}{\normalfont\itshape}{\mathit}
\DeclareOldFontCommand{\sl}{\normalfont\slshape}{\@nomath\sl}
\DeclareOldFontCommand{\sc}{\normalfont\scshape}{\@nomath\sc}
\DeclareRobustCommand{\cal}{\@fontswitch{\relax}{\mathcal}}
\DeclareRobustCommand{\mit}{\@fontswitch{\relax}{\mathnormal}}

    \let\@mkboth\@gobbletwo
    \let\chaptermark\@gobble
    \let\sectionmark\@gobble

\def\ps@headings{\def\@oddfoot{\centerline{\small --\the\c@page--}}
\let\@evenfoot\@oddfoot
}

\ps@headings

  \renewcommand{\footnoterule}{%
  \kern-3\p@
  \hrule width .4\columnwidth
  \kern 2.6\p@}

 \let\savefootnoterule\footnoterule

  \let\footnoterule\relax

\let\footnoterule\savefootnoterule

\long\def\@makefntext#1{%
\noindent\hspace*{1em}\@makefnmark\,#1}

\def\journalname#1{\def\thejournalname{#1}}
\journalname{Please set Journal Name by using {\tt\string\journalname}}

\def\title#1{\global\c@footnote=0\relax%
{\centering \Large\bf #1 \vskip14pt}
\def\thetitle{#1}}

\def\authors#1{{\centering \normalsize\bf #1\vskip12pt}}
\def\affil#1{$^{#1}$\ignorespaces}
\def\affiliation#1#2{\vskip-.5\parskip\relax{\centering{\footnotesize
$^{#1}$#2\relax}\vskip-\parskip}}

\def\correspondingauthor#1#2{{\let\@thefnmark\relax\@footnotetext{\noindent\vrule
height 18pt width0pt\relax\hbox to-8pt{}{\small
Corresponding author: #1,
{\tt #2}}}}}

\def\thanks#1{{\renewcommand\thefootnote{\@fnsymbol\c@footnote}%
    \def\@makefnmark{\rlap{\@textsuperscript{\normalfont\@thefnmark}}}%
    \long\def\@makefntext##1{\noindent\hskip-9pt\hb@xt@1.8em{%
                \hss\@textsuperscript{\normalfont\@thefnmark}}##1}\footnote{#1}\
		}}

\def\keypoints{\vskip24pt\vskip1sp\subsection*{Key Points:}
\begin{itemize}}
\def\endkeypoints{\end{itemize}}

\def\abstract{\newpage\noindent{\bf Abstract}\vskip-\parskip
\global\c@footnote=0\relax%
\noindent\ignorespaces}

\newcounter {section}
\newcounter {subsection}[section]
\newcounter {subsubsection}[subsection]
\newcounter {paragraph}[subsubsection]
\newcounter {subparagraph}[paragraph]

\renewcommand{\thesection}      {\arabic{section}}
\renewcommand{\thesubsection}   {\thesection.\arabic{subsection}}
\renewcommand{\thesubsubsection}{\thesubsection.\arabic{subsubsection}}

\newcommand{\@chapapp}{\chaptername}

\def\@seccntformat#1{\csname the#1\endcsname\ \ }

\newcommand\section{\@startsection {section}{1}{\z@}%
                                   {\ifdraft18pt plus 1pt minus
				   1pt\else 12pt plus 1pt minus 1pt\fi}%
                                   {1sp}%
                                   {\bignormalsize\bfseries\boldmath}}

\newcommand\subsection{\@startsection{subsection}{2}{\parindent}%
                                   {\ifdraft 12pt\else 8pt\fi}%
                                   {1sp}%
                                   {\normalfont\bf\boldmath}}

\newcommand\subsubsection{\@startsection{subsubsection}{3}{\parindent}%
                                   {\ifdraft 12pt\else 8pt\fi}%
                                   {1sp}%
                                   {\normalfont\itshape\bfseries}}

\newcommand\paragraph{\@startsection{paragraph}{4}{\parindent}%
                                    {3pt plus 1pt minus 1pt}%
                                    {-1em}%
                                    {\normalfont\normalsize\itshape}}

\newcommand\subparagraph{\@startsection{subparagraph}{5}{\parindent}%
                                    {3pt plus 1pt minus 1pt}%
                                    {-1em}%
                                      {\normalfont\normalsize\itshape}}

\long\def\@caption#1[#2]#3{%
  \par
  \begingroup
    \@parboxrestore
    \normalsize
\linenumbers
    \@makecaption{\csname fnum@#1\endcsname}{\ignorespaces #3}\par
  \endgroup}
\def\@float#1{%
  \@ifnextchar[%
    {\@xfloat{#1}}%
    {\edef\reserved@a{\noexpand\@xfloat{#1}[\csname fps@#1\endcsname]}%
     \reserved@a}}
\def\@dblfloat{%
  \if@twocolumn\let\reserved@a\@dbflt\else\let\reserved@a\@float\fi
  \reserved@a}

\newcounter{figure}
\renewcommand{\thefigure}{\arabic{figure}}

\def\fps@figure{tbp} 
\def\ftype@figure{1} 
\def\ext@figure{lof} 
\def\fnum@figure{\figurename~~\thefigure} 

\newenvironment{figure}
               {\@float{figure}}
               {\end@float}

\newenvironment{figure*}
               {\@dblfloat{figure}}
               {\end@dblfloat}

\newcounter{table}
\renewcommand{\thetable}{\@arabic\c@table}
\def\fps@table{tbp}
\def\ftype@table{2}
\def\ext@table{lot}
\def\fnum@table{\tablename~\thetable}
\newenvironment{table}
               {\@float{table}}
               {\end@float}
\newenvironment{table*}
               {\@dblfloat{table}}
               {\end@dblfloat}

\newlength\abovecaptionskip
\newlength\belowcaptionskip
\def\xfigure{figure}

\long\def\@makecaption#1#2{%
{\small
\ifx\@captype\xfigure
\vskip\abovecaptionskip\fi
{\ifturnofflinenums\else\ifnumlines\internallinenumbers\fi\fi
 \sbox\@tempboxa{\bf#1.\quad \rm #2}%
  \ifdim \wd\@tempboxa >.9\hsize
\bf #1.\quad\rm\relax #2\par
  \else
{\centering
 \bf #1.\rm\quad #2
\vskip1sp}
  \fi}
\ifx\@captype\xfigure\else
  \vskip\belowcaptionskip\fi
}}

\def\xtable{table}
\def\@array[#1]#2{\setbox\@arstrutbox=\hbox{\vrule
     height\arraystretch \ht\strutbox
     depth\arraystretch \dp\strutbox
     width\z@}\@mkpream{#2}\edef\@preamble{\halign \noexpand\@halignto
\bgroup%
\tabskip\z@\@arstrut\@preamble
\ifx\@captype\xtable\hskip-\tabcolsep\fi  
\tabskip\z@ \cr}%
\let\@startpbox\@@startpbox \let\@endpbox\@@endpbox%
  \if #1t\vtop \else \if#1b\vbox \else \vcenter \fi\fi%
  \bgroup\let\par\relax%
  \let\@sharp##\let\protect\relax \lineskip\z@\baselineskip\z@\@preamble}

\def\new@tabacol{\edef\@preamble{\@preamble\hskip0pt}}

\def\@tabclassz{\ifcase \@lastchclass\@acolampacol%
\or \@ampacol \or
   \or \or \@addamp \or \@acolampacol\or \@firstampfalse
\ifx\@captype\xtable \new@tabacol\else\@tabacol \fi%
\fi%
\edef\@preamble{\@preamble%
  \ifcase \@chnum%
     \hfil\ignorespaces\@sharp\unskip\hfil%
     \or \ignorespaces\@sharp\unskip\hfil%
     \or \hfil\hskip\z@ \ignorespaces\@sharp\unskip\fi}}

\let\savehline\hline
\def\hline{\noalign{\vskip3pt}\savehline\noalign{\vskip3pt}}

\def\@listI{\leftmargin\leftmargini
            \parsep 0\p@ 
            \topsep 4\p@ 
            \itemsep1\p@ 
}
\let\@listi\@listI
\@listi

\def\@listii {\leftmargin\leftmarginii
              \labelwidth\leftmarginii
              \advance\labelwidth-\labelsep
              \topsep    4\p@ \@plus2\p@ \@minus\p@
              \parsep    2\p@ \@plus\p@  \@minus\p@
              \itemsep   \parsep}
\def\@listiii{\leftmargin\leftmarginiii
              \labelwidth\leftmarginiii
              \advance\labelwidth-\labelsep
              \topsep    2\p@ \@plus\p@\@minus\p@
              \parsep    \z@
              \partopsep \p@ \@plus\z@ \@minus\p@
              \itemsep   \topsep}
\def\@listiv {\leftmargin\leftmarginiv
              \labelwidth\leftmarginiv
              \advance\labelwidth-\labelsep}
\def\@listv  {\leftmargin\leftmarginv
              \labelwidth\leftmarginv
              \advance\labelwidth-\labelsep}
\def\@listvi {\leftmargin\leftmarginvi
              \labelwidth\leftmarginvi
              \advance\labelwidth-\labelsep}

\leftmargin\leftmargini
\labelwidth\leftmargini\advance\labelwidth-\labelsep

\@beginparpenalty -\@lowpenalty
\@endparpenalty   -\@lowpenalty
\@itempenalty     -\@lowpenalty

\renewcommand{\theenumi}{\arabic{enumi}}
\renewcommand{\theenumii}{\alph{enumii}}
\renewcommand{\theenumiii}{\roman{enumiii}}
\renewcommand{\theenumiv}{\Alph{enumiv}}

\renewcommand{\p@enumii}{\theenumi}
\renewcommand{\p@enumiii}{\theenumi(\theenumii)}
\renewcommand{\p@enumiv}{\p@enumiii\theenumiii}

\newcommand{\labelitemi}{\raise.4ex\hbox{\tiny$\bullet$}}

\newcommand{\labelitemiii}{$\m@th\ast$}
\newcommand{\labelitemiv}{$\m@th\cdot$}

\newenvironment{description}
               {\list{}{\labelwidth\z@ \itemindent-\leftmargin
                        }}
               {\endlist}

\newcommand{\today}{\ifcase\month\or
  January\or February\or March\or April\or May\or June\or
  July\or August\or September\or October\or November\or December\fi
  \space\number\day, \number\year}

\newenvironment{quotation}
               {\small
\list{}{\listparindent 1.5em%
                        \itemindent    \listparindent
                        \rightmargin   \leftmargin
                        \parsep        \z@ \@plus\p@}%
                \item[]}
               {\endlist}

\newif\ifappendon
\newif\ifupperappend

\def\appendix{%
\def\@currentlabel{\Alph{section}:} 
\@addtoreset{equation}{section}
\@addtoreset{table}{section}
\@addtoreset{figure}{section}
\renewcommand{\thesection}{Appendix \Alph{section}} 
\renewcommand{\theequation}{\Alph{section}\arabic{equation}}
\renewcommand{\thefigure}{\Alph{section}\arabic{figure}}
\renewcommand{\thetable}{\Alph{section}\arabic{table}}
\global\appendontrue\goodbreak
\global\c@section=0
\global\c@equation=0
\global\c@figure=0
\global\c@table=0
\def\thesection{Appendix \Alph{section}} 
\def\thesubsection{\Alph{section}\@arabic{\c@subsection}}
\def\thesubsubsection{\thesubsection\@arabic{\c@subsubsection}}
\def\thesubsubsubsection{\thesubsubsection\@arabic{\c@subsubsection}}
}

\def\glossary{\bgroup
\section*{Glossary}
\description
\def\term##1{\item[##1]}}
\def\endglossary{\enddescription\vskip12pt\egroup}

\def\acronyms{\bgroup
\section*{Acronyms}
\description
\def\acro##1{\item[##1]}}
\def\endacronyms{\enddescription\vskip12pt\egroup}

\def\notation{\bgroup
\section*{Notation}
\description
\def\notation##1{\item[\boldmath ##1]}}
\def\endnotation{\enddescription\vskip12pt\egroup}

\def\acknowledgments{\vskip12pt\noindent{\bf
Acknowledgments\vrule depth 6pt
width0pt\relax}\\*\noindent\ignorespaces}

\def\contrib{\vskip12pt\noindent{\bf
Author Contribution Statement\vrule depth 6pt
width0pt\relax}\\*\noindent\ignorespaces}

\def\conflict{\vskip12pt\noindent{\bf
Conflicts of Interest\vrule depth 6pt
width0pt\relax}\\*\noindent\ignorespaces}

\def\data{\vskip12pt\noindent{\bf
Data Availability Statement\vrule depth 6pt
width0pt\relax}\\*\noindent\ignorespaces}

\def\@cite#1#2{{#1\if@tempswa , #2\fi}}

\def\@citex[#1]#2{%
  \let\@citea\@empty
  \@cite{\@for\@citeb:=#2\do
    {\@citea\def\@citea{,\penalty\@m\ }%
     \edef\@citeb{\expandafter\@firstofone\@citeb}%
     \if@filesw\immediate\write\@auxout{\string\citation{\@citeb}}\fi
     \@ifundefined{b@\@citeb}{\mbox{\reset@font\bfseries ?}%
       \G@refundefinedtrue
       \@latex@warning
         {Citation `\@citeb' on page \thepage \space undefined}}%
       {
\csname b@\@citeb\endcsname
}}}{#1}}

\newdimen\bibindent
\def\refname{References}
\newenvironment{thebibliography}[1]
     {\section*{\refname
        \@mkboth{\MakeUppercase\refname}{\MakeUppercase\refname}}%
      \list{\@biblabel{\@arabic\c@enumiv}}%
           {\settowidth\labelwidth{\@biblabel{#1}}%
            \leftmargin\labelwidth
            \advance\leftmargin\labelsep
            \@openbib@code
            \usecounter{enumiv}%
            \let\p@enumiv\@empty
            \renewcommand\theenumiv{\@arabic\c@enumiv}}%
      \sloppy
      \clubpenalty4000
      \@clubpenalty \clubpenalty
      \widowpenalty4000%
      \sfcode`\.\@m}
     {\def\@noitemerr
       {\@latex@warning{Empty `thebibliography' environment}}%
      \endlist}

\def\newblock{\hskip .11em\@plus.33em\@minus.07em}

\RequirePackage{csquotes}
\RequirePackage[style=apa, backend=biber, natbib=true]{biblatex}
\DeclareSourcemap{\maps[datatype=bibtex]{\map{\step[fieldset=urldate, null]}}}

\makeatother

\usepackage{url} 
\usepackage{lineno}
\usepackage{soul}
\usepackage{siunitx}
\usepackage{multirow}
\usepackage{comment}
\usepackage[table]{xcolor}
\definecolor{cMin}      {HTML}{66CC66}   
\definecolor{cLow}      {HTML}{c5f888}   
\definecolor{cMid}      {HTML}{a6eaff}   
\definecolor{cHigh}     {HTML}{CC99FF}   
\definecolor{cMax}      {HTML}{FF6666}   

\definecolor{cMin}      {HTML}{f9f06b}   
\definecolor{cLow}      {HTML}{f7ca61}   
\definecolor{cMid}      {HTML}{f4a458}   
\definecolor{cHigh}     {HTML}{f27f4e}  
\definecolor{cMax}      {HTML}{ef5945}  

\definecolor{cMin}      {HTML}{b7f0c3}   
\definecolor{cLow}      {HTML}{a4d393}   
\definecolor{cMid}      {HTML}{b8b783}   
\definecolor{cHigh}     {HTML}{e17e62}  
\definecolor{cMax}      {HTML}{f66151}   

\drafttrue
\AtBeginEnvironment{table}{\draftfalse}
\AtBeginEnvironment{table*}{\draftfalse}

\usepackage{todonotes}
\usepackage{amsmath, amssymb}
\usepackage{amsthm}
\theoremstyle{definition}
\newtheorem{definition}{Definition}[section]

\graphicspath{{images/}}

\usepackage[final]{hyperref}
\hypersetup{
    colorlinks=true,
    citecolor=blue,         
    linkcolor=magenta,      
    urlcolor=magenta,
    filecolor=magenta,
    pdftitle={Universal Differential Equations for aquatic sciences: application to forecasting lake thermal stratification},
    }

\begin{document}

\title{Universal Differential Equations for aquatic sciences: application to forecasting lake thermal stratification}

\authors{David Métivier\affil{1}, Ali Elhishi\affil{1}, Mathieu Le Séac'h\affil{1}, Céline Casenave\affil{1}, Brigitte Vinçon-Leite\affil{2}}

\affiliation{1}{MISTEA, Universit\'e de Montpellier, INRAE, Institut Agro, Montpellier, France}
\affiliation{2}{LEESU, École nationale des ponts et chaussées, Institut Polytechnique de Paris, UPEC, F-77455 Marne-la-Vallée, Paris, France}

\correspondingauthor{David Métivier}{david.metivier@inrae.fr}

\textbf{Scientific Significance Statement}
Machine learning has transformed many fields, but its success in forecasting ecological time series remains partial. Data-driven models trained on short, noisy records often fail beyond their training conditions, whereas process-based models are either approximate, empirical or incomplete. Universal Differential Equations (UDEs) are hybrid physics--machine-learning models that naturally extend the differential equations at the core of many process-based models. Unlike generic machine-learning tools, they do not require a completely different approach: the imperfect process model is kept, and a small neural network learns only what it misses. In this paper, we introduce UDEs to limnology for the forecasting of lake thermal dynamics and stratification, which control water quality, ecosystem health, and climate-change resilience. We use a minimal model of water temperature at five depths, driven by air temperature alone, and test it on a shallow urban lake. We compare it thoroughly with an expert lake model calibrated on the same site, with the minimal physical model alone and with two purely data-driven models. The comparison covers 7-day forecasts, used in operational management, and long-term simulations, which must remain physically consistent to reveal trends. Our model gave the best 7-day forecasts and matched the calibrated lake model over an 18-month simulation, while the data-driven models diverged. It also best reproduced thermal stratification, a key driver of cyanobacterial blooms. Finally, we propose new UDE couplings and training guidelines for cases where the process model is only approximate. Both can be transferred to other aquatic variables and systems.

\begin{abstract}
  Predicting lake thermal dynamics is crucial for lake management, particularly under increasing anthropogenic pressures and climate change.
  Current methods rely either on physics-based models, which are often complex and difficult to calibrate, or on purely data-driven approaches, which may lack interpretability and physical consistency while offering only short-term predictions.
  We show how Universal Differential Equations (UDEs), hybrid models that add neural networks to existing, even approximate, physics-based equations, can enhance forecasting.
  On Lake Créteil (Paris region, France), we build a UDE from minimal physics to predict water temperature at five depths and benchmark it against physics-based and data-driven models.
  For 7-day forecasting, the UDE is the most accurate, and for long-term prediction it is on par with the physics-based model while best reproducing stratification---all with $\sim 90\times$ fewer parameters than a purely data-driven model.
  We also provide guidelines on UDE architecture and training, transferable to other aquatic variables and systems.
\end{abstract}


%
%

Freshwater lakes are important ecological habitats and water resources. Considered as sentinels of climate change \citep{2009_adrian_sentinels_lakes}, they are strongly affected by anthropogenic pressures and increasingly suffer from health issues \citep{2024_weyhenmeyer_lake_health}. A key driver of lake health is thermal stratification \citep{hessen_lake_2024}, the separation of the water column into layers of different temperature and density: in temperate lakes it develops from spring to autumn as the surface warms faster than the bottom, inhibiting vertical mixing and influencing nutrient cycling, oxygen depletion and biological activity. In shallow lakes, seasonal stratification is generally discontinuous but can last several weeks. In particular, stable stratification favours cyanobacteria, which can proliferate and cause bloom events \citep{paerlHarmfulCyanobacterialBlooms2013}. Such blooms can degrade ecosystem functioning: the decomposition of bloom biomass can lead to oxygen depletion and increasing fish kills, and some cyanobacteria species can release toxins harmful to aquatic life and humans \citep{2010_araoz_NeurotoxicCyanobacterialToxins}, with direct impacts on drinking water supply, tourism and public health. Climate change is also expected to further promote such blooms \citep{goblerClimateChangeHarmful2020}.

Accurately forecasting thermal dynamics in the water column is therefore essential for lake management. Short-term forecasts (days to weeks) can be used for operational early warning systems, while long-term simulations (months to years) help to understand the processes at work and explore climate scenarios, e.g. when coupled with stochastic weather generators \citep{2015_ailliot_StochasticWeatherGenerators}.

Lake temperature modeling has been widely studied since the 1980s \citep{peeters_modeling_2002,stepanenko_one-dimensional_2012,vincon-leite_long-term_2014}, with renewed attention in recent years \citep{piccioni_thermal_2021,woolway_lakes_2022,piccolroaz_lake_2024}. Existing approaches fall broadly into process-based models (e.g. MINLAKE \citep{rileyMinlakeDynamicLake1988} or GLM \citep{2019_hipsey_GeneralLakeModel}, often coupled with water-quality modules such as AED \citep{hipseyModellingAquaticEcoDynamics2022, fadelSimpleModellingApproach2019, vinconleiteShorttermForecastingCyanobacteria2017}), which are physically consistent but require extensive calibration \citep{2022_kumar_WQM}, and data-driven methods \citep{zhuForecastingSurfaceWater2020, 2026_liu_PredictingLakeSurface, 2024_lin_MultiModelMachineLearning, 2020_pyo_UsingConvolutionalNeural, zhangTwoMachineLearning2023}, which are flexible but usually target a single variable at a single depth and lack physical constraints. Hybrid frameworks aim to bridge this gap: Physics-Informed Neural Networks (PINNs) \citep{raissiPhysicsInformedDeep2017, 2022_daw_PhysicsGuidedNeuralNetworksa, bertelsPhysicsinformedMachineLearning2023} enforce physical constraints through the loss function, while Neural ODEs (NODEs)\citep{chenNeuralOrdinaryDifferential2018, 2025_worsham_GuideNeuralOrdinary} and Universal Differential Equations (UDEs) \citep{rackauckasUniversalDifferentialEquations2021} embed neural networks directly inside the governing equations. UDEs have shown promising results in weather, hydrology, glacier and ecological modeling and can even help discover or correct physical laws \citep{vermaClimODEClimateWeather2024, 2022_hoge_ImprovingHydrologicModels, 2023_bolibar_UniversalDifferentialEquationsa, 2026_buckner_RecoveringComplexEcological, 2025_strouwen_ExperimentalDesignMissing}. 
UDEs naturally extend existing process-based models, but many questions on their architecture and training remain open. 

Using lake thermal dynamics as a test case, this paper shows how approximate process models can guide machine learning through UDEs.
Our contributions are fourfold: (1) we propose a lightweight multi-depth temperature model with minimal input requirements; (2) we demonstrate its accuracy for both short- and long-term forecasting; (3) we introduce new informed UDE couplings, suited to approximate physical terms, and the training strategy on real seasonal data; and (4) we benchmark the model on a real-world case study against state-of-the-art physics-based and data-driven approaches.

\section{Materials and methods}
\label{sec:methods}

\subsection{Study site and data}
\label{sec:data}
Our study site is the small and shallow urban Lake Créteil, in the Paris region \citep{2025_vincon-leite_ImprovingUnderstandingFunctioning, 2025_paz_AssessmentGroundwaterImpactb},  that is mainly fed by groundwater. It has a maximum depth of about $\SI{6}{\meter}$, a surface area of $\SI{42}{ha}$, and is frequently affected by cyanobacterial blooms; in summer, several-week periods of thermal stratification alternate with mixing events.

\begin{figure}[ht]
      \centering
      \includegraphics[width=0.7\textwidth]{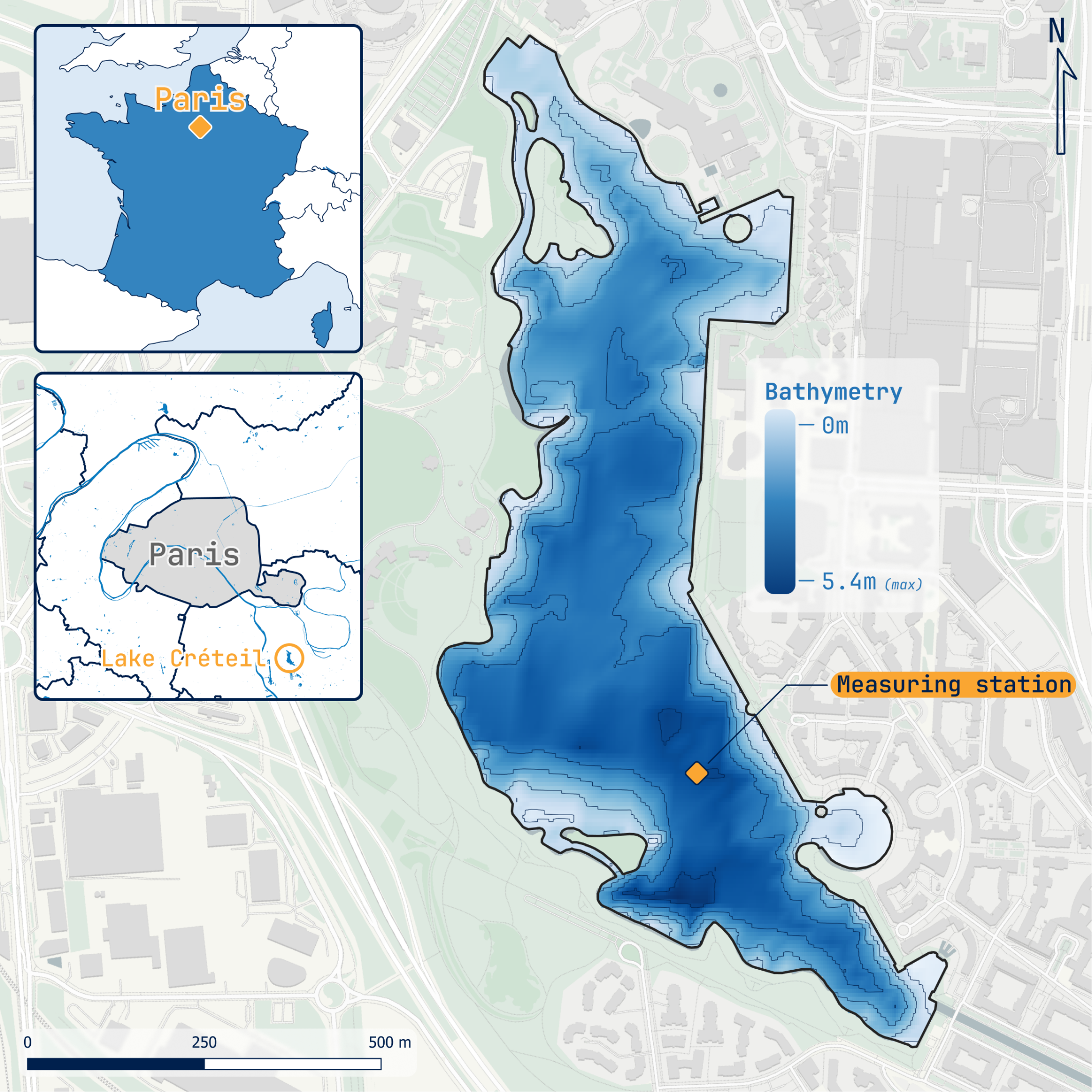}
      \caption{Lake Créteil (Credit A. Guillot-Le Goff, 2026. Sources : IGN BD TOPO; Map
            Backgound : CartoDB)  }
      \label{fig:Lake_Creteil}
\end{figure}

We use nineteen months of high-frequency data (October 2022 to July 2024), combining in-lake observations at a fixed point (Figure~\ref{fig:Lake_Creteil}) with meteorological data from the lake weather station.

\begin{figure}[ht]
      \centering
      \includegraphics[width=\textwidth]{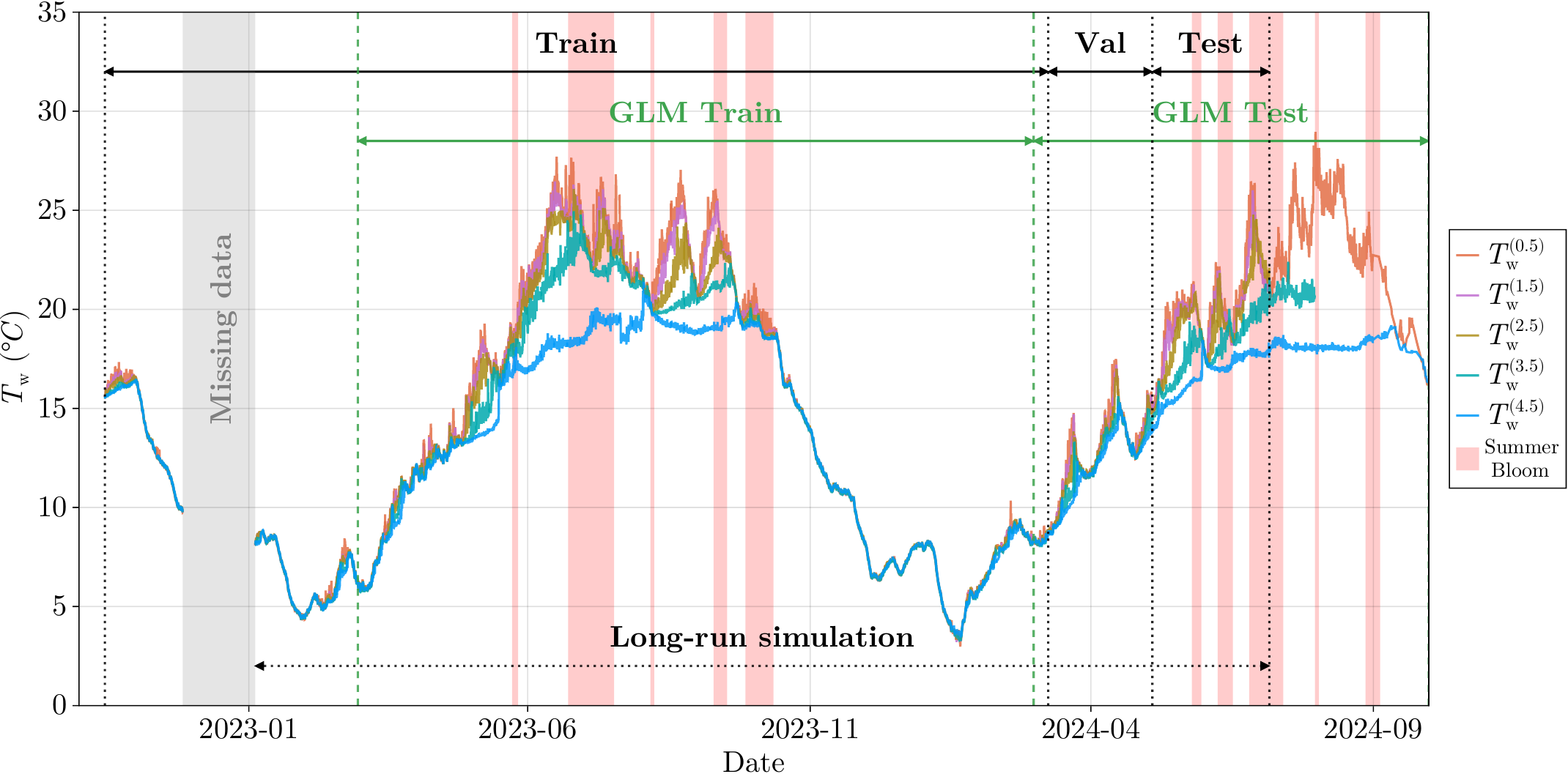}
      \caption{Water temperature at different depths as a function of time.
            The horizontal black arrows indicate the different training/validation/test periods (see Section \ref{sec:datadecomposition}).
            The General Lake Model (GLM), used for the benchmarking, has a different decomposition shown with green arrows (see Section \ref{sec:glm}).
            In red, we show summer periods (May to September) where the measured lake chlorophyll-a concentration is above \SI{15}{\micro\gram\per\liter} which can be considered as a bloom event.
            The span of the long term simulation (dotted black arrow) is also shown (see Section \ref{sec:longrun}).
      }
      \label{fig:brute_temp}
\end{figure}

At the monitoring station, water temperature $T_{\mathrm{w}}^{(z)}$ (\si{\celsius}) was measured at five depths $z \in \mathcal{D}_z := \left\lbrace \SI{0.5}{\meter}, \SI{1.5}{\meter}, \SI{2.5}{\meter}, \SI{3.5}{\meter}, \SI{4.5}{\meter} \right\rbrace$ every \( \SI{15}{\minute} \). Figure~\ref{fig:brute_temp} shows these time-series and the train/validation/test split (Section~\ref{sec:training}). The figure also reports on summer bloom events. 

Over the period, the lake is fully mixed from November to February and stratifies in spring and summer. A cyanobacterial
bloom event near the end of the test period (late June to mid-July 2024, shown in red in Figure~\ref{fig:brute_temp}) coincides with strong stratification, a challenging forecasting scenario.

Meteorological data (air temperature $T_{\mathrm{air}}$, shortwave and longwave radiation, relative humidity, wind speed, precipitation) were recorded every \( \SI{5}{\minute} \). All data are aggregated hourly ($\Delta_t = \SI{1}{\hour}$); preprocessing is detailed in \ref{sec:pretraitementdesdonnees}.

\subsection{Models}
\label{sec:models}
We compare several models: two process-based models that are MinPhy (a minimal model, also used as the physical component of the UDEs) and the more complex 1D vertical General Lake Model (GLM); a Long Short-Term Memory (LSTM) network and a Neural ODE (NODE), two purely data-driven; and three UDE configurations.

\subsubsection{Notation}
We denote by $t$ the time, $T_a(t)$ the air temperature, and $T_{\mathrm{w}}^{(z)}(t)$ the water temperature at depth $z$. The variable of interest $u$ is the vector of $d_u=5$ depth temperatures
\begin{equation}
      \forall t>0,\quad u(t) = \left(T_{\mathrm{w}}^{(0.5)}(t), T_{\mathrm{w}}^{(1.5)}(t), T_{\mathrm{w}}^{(2.5)}(t), T_{\mathrm{w}}^{(3.5)}(t), T_{\mathrm{w}}^{(4.5)}(t)\right)^\top.
      \label{eq:u}
\end{equation}
 The objective is to simulate the evolution of $u$ given an external forcing $g$ and fixed parameters $\theta$. 
 
 In the sequel, we write $f_\theta^{(\mathrm{MODEL})}$ for a function named $\mathrm{MODEL}$ with fixed parameters $\theta$. The full nomenclature and the summary of the compared models (Table~\ref{table:nomenclature} and \ref{table:models}) are given in \ref{app:notation}.

\subsubsection{Minimal physics model (MinPhy)}
\label{sec:minphy}

MinPhy serves both as a baseline and as the physical component of the UDEs.
It is a model of the form:
\begin{equation}
      \frac{\mathrm{d}u}{\mathrm{d}t}(t)=f^{(\mathrm{MinPhy})}_{\varphi}(u(t), T_a(t))
      \label{eq:minphy0}
\end{equation}
where the expression of function $f^{(\mathrm{MinPhy})}_{\varphi}$ is given by Eq.~\eqref{eq:minphy}.

MinPhy is deliberately simple and driven only by air temperature; it omits processes such as solar-light attenuation with depth or wind-induced mixing \citep{jiHydrodynamics2017}, which could be added for other lakes.

The surface temperature $T_{\mathrm{w}}^{(0.5)}$ follows the reduced model of \citet{piccolroazSimpleLumpedModel2013}, shown to generalise across lakes and to outperform data-driven models \citep{toffolonPredictionSurfaceTemperature2014, zhuForecastingSurfaceWater2020}:
\begin{align}
      \frac{\mathrm{d} T_{\mathrm{w}}^{(0.5)}(t)}{\mathrm{d} t} & = \underbrace{\frac{\varphi_1 + \varphi_2 (T_a(t) - T_{\mathrm{w}}^{(0.5)}(t)) + \varphi_3 T_{\mathrm{w}}^{(0.5)}(t)}{\mathrm{H}(T_{\mathrm{w}}^{(0.5)}(t) - T_{\mathrm{ref}}, \varphi_4)}}_{:= f_{\varphi_{\mathrm{surface}}}^{(0.5)}(T_{\mathrm{w}}^{(0.5)}(t), T_a(t))},
      \label{eq:surface_temp}
\end{align}
where $\varphi_{\mathrm{surface}} = \{\varphi_1,\ldots,\varphi_4\}$ are parameters, $T_{\mathrm{ref}} = \SI{4}{\celsius}$, and $\mathrm{H}$ is a dimensionless function of the surface heat-exchange-layer depth (see Eq.~\eqref{eq:H}). The temperature at the other depths $z$ is obtained by discretizing the advection--diffusion equation \citep{jiHydrodynamics2017}:
\begin{align}
      \label{eq:depth_temp}
      \frac{\mathrm{d} T_{\mathrm{w}}^{(z)}(t)}{\mathrm{d} t} & = \underbrace{A_{z} \frac{T_{\mathrm{w}}^{(z+1)}(t) - 2T_{\mathrm{w}}^{(z)}(t) + T_{\mathrm{w}}^{(z-1)}(t)}{(\Delta z)^2} - w_{z} \frac{T_{\mathrm{w}}^{(z+1)}(t) - T_{\mathrm{w}}^{(z-1)}(t)}{2\Delta z}}_{:= f_{\varphi_{\mathrm{depth}}}^{(z)}(T_{\mathrm{w}}^{(z-1)}(t), T_{\mathrm{w}}^{(z)}(t), T_{\mathrm{w}}^{(z+1)}(t))},
\end{align}
with turbulent mixing coefficient $A_z$, vertical advection velocity $w_z$ and $\Delta z = \SI{1}{\meter}$; solar radiation attenuation is neglected to keep the model driven by air temperature alone. The surface provides the upper boundary condition, and a constant $T_{\mathrm{w}}^{(5.5)} = \SI{4}{\celsius}$ (the freshwater density maximum) is imposed at the bottom. See \ref{app:modeldetails} for a discussion on alternative choices.

Stacking the surface Eq.~\eqref{eq:surface_temp} and depth Eq.~\eqref{eq:depth_temp} terms, the complete Minimal Physics model (MinPhy) is
\begin{align}
      f^{(\mathrm{MinPhy})}_{\varphi}(u(t), T_a(t)) =
      \begin{bmatrix}
            f^{(0.5)}_{\varphi_{\mathrm{surface}}}(T_{\mathrm{w}}^{(0.5)}(t), T_a(t))                                             \\
            f^{(1.5)}_{\varphi_{\mathrm{depth}}}(T_{\mathrm{w}}^{(0.5)}(t), T_{\mathrm{w}}^{(1.5)}(t), T_{\mathrm{w}}^{(2.5)}(t)) \\
            f^{(2.5)}_{\varphi_{\mathrm{depth}}}(T_{\mathrm{w}}^{(1.5)}(t), T_{\mathrm{w}}^{(2.5)}(t), T_{\mathrm{w}}^{(3.5)}(t)) \\
            f^{(3.5)}_{\varphi_{\mathrm{depth}}}(T_{\mathrm{w}}^{(2.5)}(t), T_{\mathrm{w}}^{(3.5)}(t), T_{\mathrm{w}}^{(4.5)}(t)) \\
            f^{(4.5)}_{\varphi_{\mathrm{depth}}}(T_{\mathrm{w}}^{(3.5)}(t), T_{\mathrm{w}}^{(4.5)}(t))
      \end{bmatrix},
      \label{eq:minphy}
\end{align}
where $u(t)$ denotes the temperature vector at all depths Eq.~\eqref{eq:u} and $\varphi=\left\{\varphi_{\mathrm{surface}},\varphi_{\mathrm{depth}} \right\}$.

\subsubsection{General Lake Model (GLM)}
\label{sec:glm}

The General Lake Model (GLM) is an open‑source, one‑dimensional (vertical) lake model designed for the simulation of physical lake processes over time \citep{2019_hipsey_GeneralLakeModel}. It enables to compute water level, water‑temperature profiles, stratification and vertical mixing, surface heat exchange, ice cover and inflow‑outflow dynamics based on meteorological and hydrological forcings. GLM has been implemented on a wide range of lake sizes, shapes and climates \citep{bruce2018multi}, and can be coupled with biogeochemical or ecological modules such as the Aquatic EcoDynamics (AED) library \citep{hipseyModellingAquaticEcoDynamics2022} to assess water‑quality and ecosystem responses (e.g., nutrients, phytoplankton).
GLM is a deterministic process-based model requiring extensive inputs---morphometry, meteorological and inflow/outflow forcings, initial conditions, and many parameters that must be calibrated. It was calibrated on Lake Créteil in a separate study \citep{2025_paz_AssessmentGroundwaterImpactb}: among the $14$ configuration parameters and $26$ equation parameters, $4$ were selected by sensitivity analysis and calibrated with the Covariance Matrix Adaptation Evolution Strategy (CMA-ES) over March 2023--March 2024 (test period to October 2024).

\subsubsection{Long Short-Term Memory (LSTM) network}
\label{sec:lstm}

Our first data-driven baseline is a recurrent neural network with a Long Short-Term Memory (LSTM) architecture \citep{1997_hochreiter_LongShortTermMemory}, widely used for time-series forecasting \citep{2024_li_DeepLearningModels, LU20252403} including lake surface temperature \citep{2026_liu_PredictingLakeSurface}.

To allow both short- and long-term forecasting with a single model, we adopt a fully autoregressive formulation rather than a fixed-horizon sequence-to-sequence one: initialized with the observed temperatures, the network predicts the five temperatures one step ahead from the previous prediction and the current air temperature ($6$ input features in total), and is rolled out over arbitrary horizons without requiring future temperature observations. The detailed formulation and equations are given in \ref{app:modeldetails}.
Unlike the UDE and NODE models, the LSTM is trained with single shooting (see Section~\ref{subsec:methodedentrainement}), i.e. all training windows are used simultaneously.

\subsubsection{Neural ODE (NODE)}
\label{sec:node}

A \emph{Neural ODE} \citep{chenNeuralOrdinaryDifferential2018} is an ordinary differential equation whose vector field is parameterized by a neural network. In the present paper, the considered Neural ODE writes:
\begin{equation}
      \label{eq:nodedef}
      \frac{\mathrm{d} u}{\mathrm{d} t} = f_\theta^{(\mathrm{NODE})} (u(t), T_a(t));
\end{equation}
with $f_\theta^{(\mathrm{NODE})}$ a neural network of learnable parameters $\theta$ (architecture in \ref{app:training}).
Neural ODEs are a continuous-depth generalization of residual networks \citep{2020_paoletti_NeuralOrdinaryDifferential}; unlike the UDE (Section~\ref{sec:udess}), the NODE contains no physical term and is purely data-driven.

\subsubsection{Hybrid model: Universal Differential Equations (UDE)}
\label{sec:udess}

\emph{Universal Differential Equations} (UDE) \citep{rackauckasUniversalDifferentialEquations2021} extend Neural ODEs by combining a physics-based term with a neural network term, enforcing physical coherence while preserving data-driven flexibility. Here the physical component is the MinPhy function $f_\varphi^{(\mathrm{MinPhy})}$ (Section~\ref{sec:minphy}); the neural component $f^{(\mathrm{NN})}_{\theta}$ is a feedforward network with one or two hidden layers whose size and activation are tuned (Section~\ref{sec:training}) and which, unlike MinPhy, lets the surface temperature depend on all depths.

Inspired by the residual architecture presented in \citet{2022_daw_PhysicsGuidedNeuralNetworksa}, we consider three UDE configurations of increasing coupling between the physical and neural components.

\paragraph*{Additive (A) UDE.} The simplest configuration adds the physical and neural contributions independently:
\begin{equation}
      \frac{\mathrm{d} u}{\mathrm{d} t} = f_\varphi^{(\mathrm{MinPhy})} (u(t), T_a(t)) + f_\theta^{(\mathrm{NN})} (u(t), T_a(t)).
      \label{eq:ude_additive}
\end{equation}
The network learns only the residual dynamics, independently of the physical term.

\paragraph*{Additive Informed (AI) UDE.} To make the neural component explicitly aware of the physical model, we feed the physical term as an additional input to the neural network:
\begin{equation}
      \frac{\mathrm{d} u (t)}{\mathrm{d} t} = f^{(\mathrm{MinPhy})}_\varphi(u(t), T_a(t)) + f^{(\mathrm{NN})}_\theta\!\left(u(t), T_a(t), f^{(\mathrm{MinPhy})}_\varphi(u(t), T_a(t))\right).
      \label{eq:ude_add_informed}
\end{equation}
This lets the network $f^{(\mathrm{NN})}_\theta$ condition its correction on the current physical prediction $f^{(\mathrm{MinPhy})}_\varphi(u(t), T_a(t))$.

\paragraph*{Free Informed (FI) UDE.} The most flexible configuration lets the neural network learn the full dynamics, using the physical term solely as contextual input:
\begin{equation}
      \frac{\mathrm{d} u (t)}{\mathrm{d} t} = f^{(\mathrm{NN})}_\theta\!\left(u(t), T_a(t), f^{(\mathrm{MinPhy})}_\varphi(u(t), T_a(t))\right).
      \label{eq:ude_free}
\end{equation}
This configuration is particularly suited when the physical model is insufficiently accurate to contribute directly to the dynamics, but still provides useful structural information. 

\subsection{Training}
\label{sec:training}
All models except GLM (calibrated separately, Section~\ref{sec:glm}) are trained on the same dataset. We use a chronological $80/10/10$ percent train/validation/test split, each divided into disjoint 7-day windows (Figure~\ref{fig:brute_temp}); this window length matches the operational forecasting target. Models are optimized with the Adam optimizer \citep{kingmaAdamMethodStochastic2017} by minimizing the mean windowed forecast error on the training set.
The data split, architecture search, loss and mean-RMSE definitions Eq.~\eqref{eq:rmse}, optimizer settings, and the ODE-specific training choices are detailed in \ref{app:training}.
Neural ODEs, $\mathrm{MinPhy}$ and UDEs are trained with a growing-intervals strategy, and their gradients are obtained by forward-mode automatic differentiation through an adaptive ODE solver. 
The best training epoch is chosen with the validation set. Then, the learning rate, architecture and (for NODE/UDE) activation function are compared on the test set. Ideally this comparison would be made on a further held-out period, but the short record did not allow one. We compare three activation functions, the $\mathrm{tanh}$, $\mathrm{relu}$ as well as the periodic $\mathrm{snake}$ activation \citep{ziyinNeuralNetworksFail2020} (\ref{app:snake}) as it is well suited to periodic signals. 

\section{Results}
\label{sec:results}

The best configuration obtained for each model category is given in Table~\ref{tab:results}.

To assess short-term forecasting, each set is split into disjoint 7-day windows; in each window the model is initialized with the observed temperatures and integrated forward for 7~days driven only by air temperature (plus GLM's additional forcings \citep{2019_hipsey_GeneralLakeModel}). 
To assess long-horizon stability, we run each model as a single continuous integration over the full dataset (January 2023 to July 2024), initialized once and driven by the same forcings, without re-initialization nor re-training: this tests its ability to capture the seasonal cycle and avoid error accumulation over more than 18~months.

For both horizons we compute the depth-averaged and per-depth RMSE of water temperature and the RMSE of the temperature difference $\Delta T = T_{\mathrm{w}}^{(0.5)} - T_{\mathrm{w}}^{(4.5)}$, which measures how well thermal stratification is reproduced; short-term RMSE are averaged over windows Eq.~\eqref{eq:rmse}.

\begin{table}[ht]
      \footnotesize \centering
\begin{tabular}{cccccc}
difference from the smallest value in the column & \colorbox{cMin}{\phantom{AAA}}   &
\colorbox{cLow}{\phantom{AAA}}   &
\colorbox{cMid}{\phantom{AAA}}   &
\colorbox{cHigh}{\phantom{AAA}} &
\colorbox{cMax}{\phantom{AAA}}  \\
& 0               &
[0, 0.10)        &
[0.10, 0.25)                  &
[0.25, 0.50)                 &
[0.50, +$\infty$)            \\
\end{tabular}
\begin{tabular}{|r|c|c|c|c|c|c|c|c|c|c|c|}
  \hline
  \textbf{Model} & \multicolumn{3}{@{}c|@{}}{\textbf{\textbf{Configuration}}} & \multicolumn{4}{@{}c|@{}}{\textbf{\textbf{Temperature values \textit{[\si{\degreeCelsius}]}}}} & \multicolumn{4}{@{}c|@{}}{\textbf{\textbf{Temperature difference $\Delta T$ \textit{[\si{\degreeCelsius}]}}}} \\
  \cline{2-4}\cline{5-8}\cline{9-12}
   & \textit{\textbf{Activ.}} & \textit{\textbf{Topo.}} & \textit{$N_\theta$} & \textit{\textbf{Train}} & \textit{\textbf{Val}} & \textit{\textbf{Test}} & \textit{\textbf{Long}} & \textit{\textbf{Train}} & \textit{\textbf{Val}} & \textit{\textbf{Test}} & \textit{\textbf{Long}} \\
  \hline
  \textbf{UDE (FI)} & snake & 15x19 & 586 & \cellcolor{cMid}{0.42} & \cellcolor{cLow}{0.47} & \cellcolor{cMin}{0.55} & \cellcolor{cMin}{0.78} & \cellcolor{cMid}{0.50} & \cellcolor{cLow}{0.65} & \cellcolor{cMin}{0.70} & \cellcolor{cMin}{0.79} \\
  \textbf{UDE (FI)} & tanh & 16x20 & 637 & \cellcolor{cHigh}{0.56} & \cellcolor{cLow}{0.47} & \cellcolor{cMid}{0.70} & \cellcolor{cHigh}{1.21} & \cellcolor{cHigh}{0.55} & \cellcolor{cLow}{0.63} & \cellcolor{cHigh}{0.98} & \cellcolor{cHigh}{1.10} \\
  \textbf{UDE (FI)} & relu & 23 & 396 & \cellcolor{cHigh}{0.66} & \cellcolor{cLow}{0.47} & \cellcolor{cMid}{0.71} & \cellcolor{cMax}{1.61} & \cellcolor{cMax}{0.78} & \cellcolor{cLow}{0.63} & \cellcolor{cMid}{0.88} & \cellcolor{cMax}{2.20} \\
  \textbf{UDE (AI)} & snake & 16x21 & 661 & \cellcolor{cHigh}{0.61} & \cellcolor{cLow}{0.44} & \cellcolor{cMid}{0.68} & \cellcolor{cHigh}{1.20} & \cellcolor{cHigh}{0.75} & \cellcolor{cLow}{0.66} & \cellcolor{cMid}{0.83} & \cellcolor{cMid}{0.93} \\
  \textbf{UDE (AI)} & tanh & 17x2 & 255 & \cellcolor{cHigh}{0.61} & \cellcolor{cLow}{0.46} & \cellcolor{cMid}{0.72} & \cellcolor{cHigh}{1.22} & \cellcolor{cHigh}{0.74} & \cellcolor{cLow}{0.64} & \cellcolor{cHigh}{1.01} & \cellcolor{cMid}{1.02} \\
  \textbf{UDE (AI)} & relu & 19x20 & 733 & \cellcolor{cHigh}{0.69} & \cellcolor{cLow}{0.44} & \cellcolor{cMid}{0.68} & \cellcolor{cMax}{1.53} & \cellcolor{cMax}{0.95} & \cellcolor{cLow}{0.69} & \cellcolor{cHigh}{0.97} & \cellcolor{cHigh}{1.10} \\
  \textbf{UDE (A)} & snake & 30x25 & 1117 & \cellcolor{cHigh}{0.68} & \cellcolor{cLow}{0.45} & \cellcolor{cLow}{0.63} & \cellcolor{cMax}{1.53} & \cellcolor{cMax}{0.91} & \cellcolor{cMid}{0.77} & \cellcolor{cLow}{0.76} & \cellcolor{cHigh}{1.27} \\
  \textbf{UDE (A)} & tanh & 30x26 & 1151 & \cellcolor{cHigh}{0.67} & \cellcolor{cMin}{0.42} & \cellcolor{cMid}{0.70} & \cellcolor{cMax}{1.47} & \cellcolor{cMax}{0.79} & \cellcolor{cMin}{0.62} & \cellcolor{cHigh}{1.01} & \cellcolor{cMid}{1.00} \\
  \textbf{UDE (A)} & relu & 29x29 & 1223 & \cellcolor{cHigh}{0.62} & \cellcolor{cMid}{0.52} & \cellcolor{cMid}{0.74} & \cellcolor{cHigh}{1.23} & \cellcolor{cMax}{0.90} & \cellcolor{cLow}{0.66} & \cellcolor{cHigh}{1.11} & \cellcolor{cHigh}{1.05} \\
  \textbf{NODE} & snake & 12x28 & 595 & \cellcolor{cHigh}{0.55} & \cellcolor{cLow}{0.49} & \cellcolor{cMid}{0.71} & \cellcolor{cMax}{2.80} & \cellcolor{cHigh}{0.58} & \cellcolor{cLow}{0.70} & \cellcolor{cMid}{0.90} & \cellcolor{cHigh}{1.28} \\
  \textbf{NODE} & tanh & 16x5 & 227 & \cellcolor{cHigh}{0.66} & \cellcolor{cLow}{0.48} & \cellcolor{cMid}{0.72} & \cellcolor{cMax}{4.42} & \cellcolor{cHigh}{0.65} & \cellcolor{cMid}{0.76} & \cellcolor{cMid}{0.89} & \cellcolor{cMax}{2.27} \\
  \textbf{NODE} & relu & 28x13 & 643 & \cellcolor{cMax}{0.73} & \cellcolor{cMid}{0.55} & \cellcolor{cMid}{0.79} & \cellcolor{cMax}{3.94} & \cellcolor{cHigh}{0.68} & \cellcolor{cMid}{0.78} & \cellcolor{cHigh}{1.07} & \cellcolor{cMax}{1.34} \\
  \textbf{LSTM} & LSTM & 65x65 & 53630 & \cellcolor{cMin}{0.21} & \cellcolor{cMid}{0.65} & \cellcolor{cMid}{0.77} & \cellcolor{cMax}{5.71} & \cellcolor{cMin}{0.26} & \cellcolor{cLow}{0.68} & \cellcolor{cMax}{1.30} & \cellcolor{cMax}{1.42} \\
  \textbf{MinPhy} & / & / & 12 & \cellcolor{cMax}{0.89} & \cellcolor{cMid}{0.53} & \cellcolor{cMax}{1.05} & \cellcolor{cMax}{1.93} & \cellcolor{cMax}{1.01} & \cellcolor{cLow}{0.68} & \cellcolor{cMax}{1.31} & \cellcolor{cMax}{1.59} \\
  \textbf{GLM} & / & / & $40$ & \cellcolor{cMid}{0.42} & \cellcolor{cLow}{0.49} & \cellcolor{cLow}{0.61} & \cellcolor{cLow}{0.78} & \cellcolor{cHigh}{0.54} & \cellcolor{cLow}{0.67} & \cellcolor{cMid}{0.86} & \cellcolor{cHigh}{1.22} \\
  \hline
\end{tabular}
      \caption{
            Summary of model performance across different metrics. For each model, the topology and activation functions of the neural network are given when appropriate, so as the number of model parameters $N_\theta$. Train, Val, Test, and Long correspond to depth-averaged RMSE of temperature values or RMSE of temperature difference $\Delta T = T_{\mathrm{w}}^{(0.5)} - T_{\mathrm{w}}^{(4.5)}$ on the training, validation, test, and long-run prediction periods, respectively.
            The UDE configurations are denoted as follows: (A) = additive, (AI) = additive informed, (FI) = free informed.
            Time corresponds to the training time of the models. The best performance for each metric is colored in light green. A colour-coded scale has been added to highlight the difference compared with the best value recorded for the indicator in that column.
      }
      \label{tab:results}
\end{table}

\begin{figure}[!ht]
      \centering
      \includegraphics[width=\textwidth]{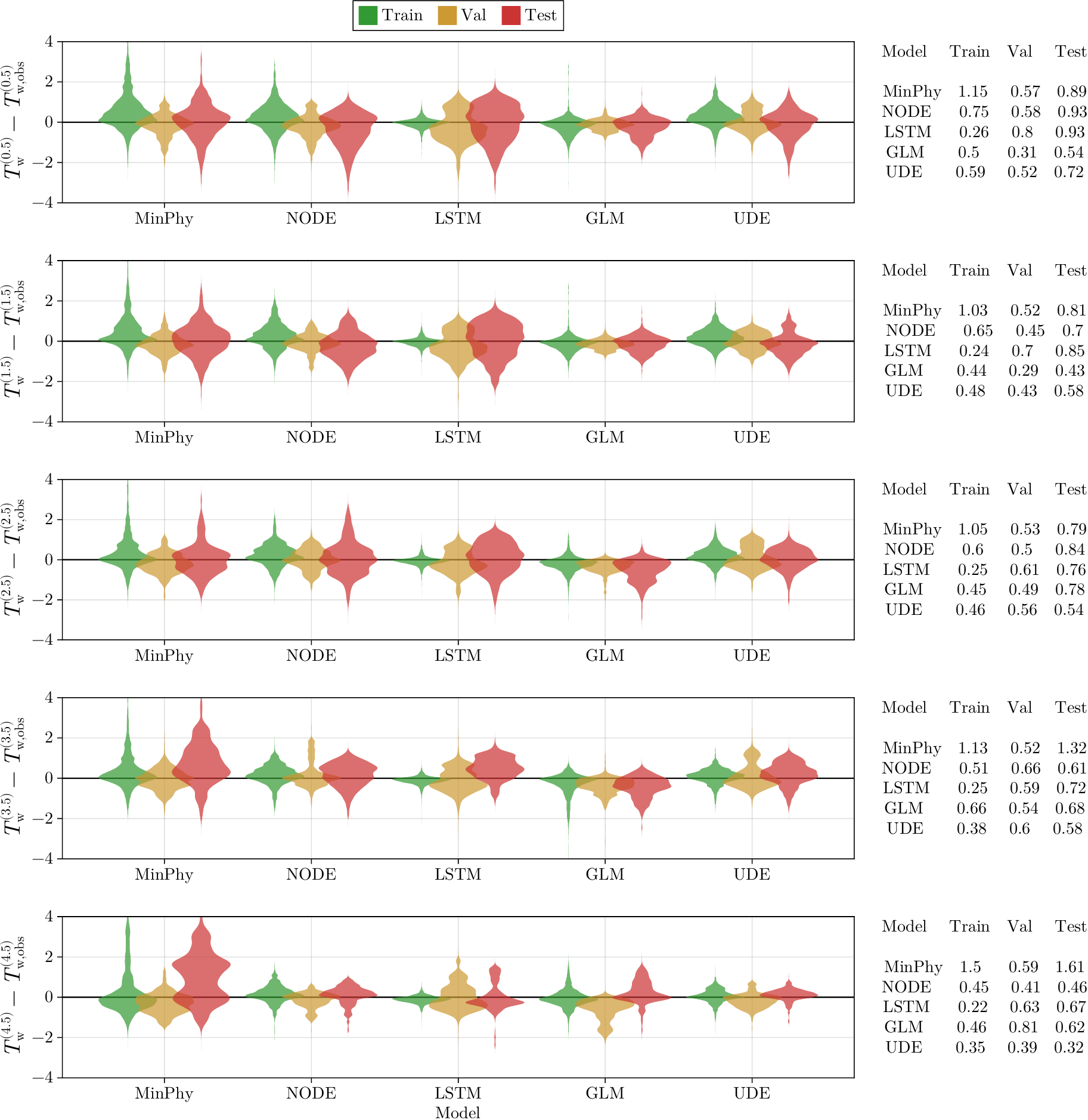}
      \caption{Per-depth seven-day temperature forecasts errors $T_{\mathrm{w}}^{(z, \mathrm{model})} - T_{\mathrm{w}}^{(z, \mathrm{obs})}$. Left: violin plots of errors on all windows on the train, validation and test sets at different depths $z \in \mathcal{D}_z := \left\lbrace \SI{0.5}{\meter}, \SI{1.5}{\meter}, \SI{2.5}{\meter}, \SI{3.5}{\meter}, \SI{4.5}{\meter} \right\rbrace$ for each model prediction. Right: table of per-depth RMSE values.}
      \label{fig:7d_set_violin}
\end{figure}

\begin{figure}[!ht]
      \centering
      \includegraphics[width=\textwidth]{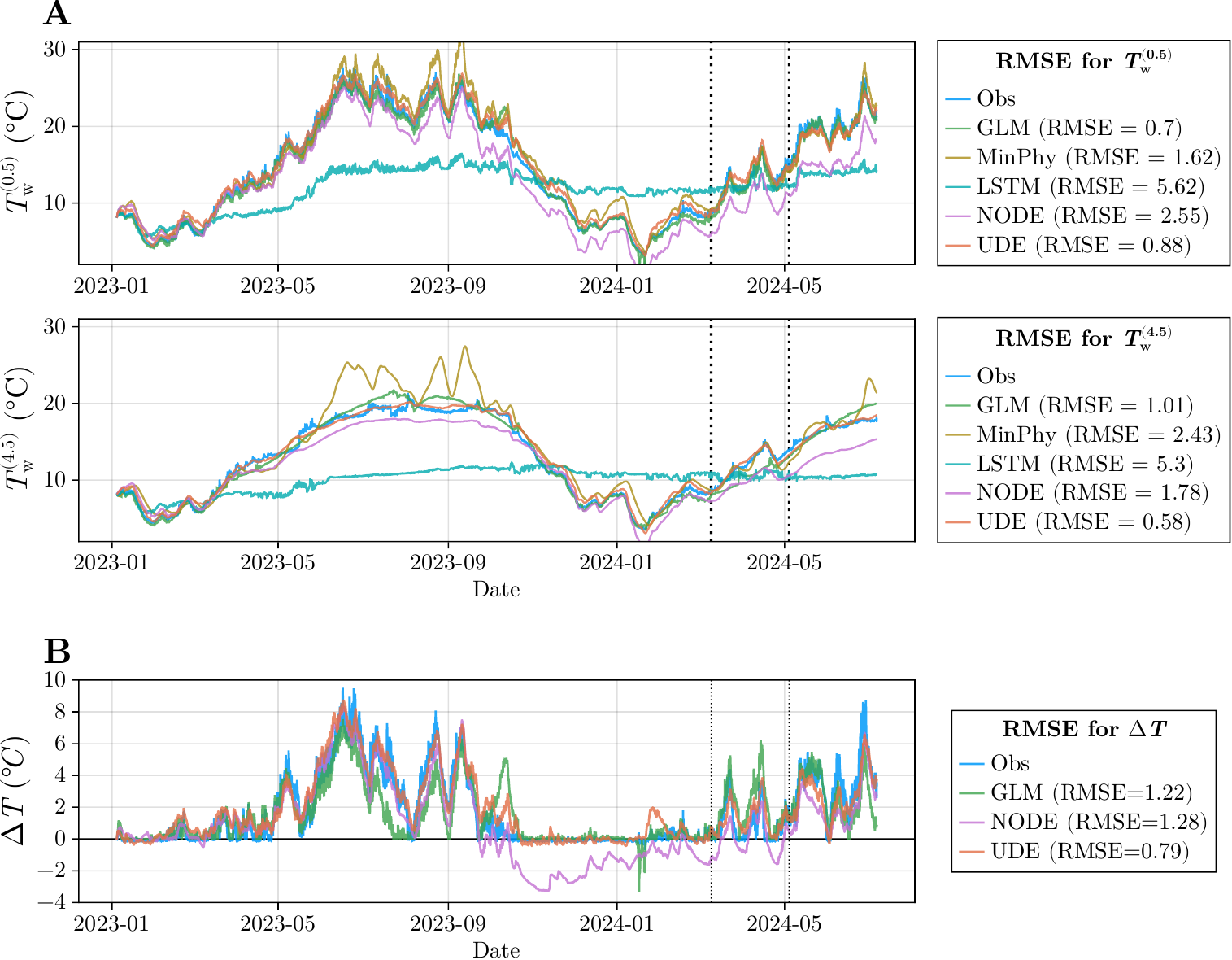}
      \caption{Long-run temperature prediction from 2023-01-01 00h to 2024-07-06 15h i.e., train+validation+test data set (delimited by the vertical dotted lines).
            \textbf{A}) At the surface (\SI{0.5}{m}) and bottom (\SI{4.5}{m}) depths over the full simulation period. Per-depth RMSE values are shown in the legend and total RMSE in Table \ref{tab:results}.
            \textbf{B}) Temperature stratification $\Delta T = T_{\mathrm{w}}^{(0.5)} - T_{\mathrm{w}}^{(4.5)}$. Only the results of UDE, GLM and NODE are shown as the LSTM and MinPhy models perform very poorly on this metric.
      }
      \label{fig:Tw_d_longrun}
\end{figure}
    
\subsection{Best UDE configurations and neural network architectures}

First note that all best UDE configurations use small two-layer networks with the $\mathrm{snake}$ activation function, which consistently outperformed $\tanh$ and $\mathrm{relu}$ both for short-term forecasting and long-run stability.
Out of all UDEs, the standard additive UDE is the one requiring the most parameters: $1117$ against $\simeq 600$ for the others (for $\mathrm{snake}$ activation). Informing the neural network about the physical model thus allows more compact architectures at similar or better performance. For comparison, the best LSTM has two stacked layers of $65$ hidden units and more than $53\,000$ parameters.

The best UDE configuration is the free informed UDE (FI) (see Eq.~\eqref{eq:ude_free}), whose RMSE is smaller than that of the other configurations for all periods except validation, where all UDEs are similar ($\SI{0.45}{\degreeCelsius}$, $\SI{0.44}{\degreeCelsius}$ and $\SI{0.47}{\degreeCelsius}$ for (A), (AI) and (FI) with snake).  
For example, on the test period for short-term forecast, the depth-averaged RMSE of (FI) UDE is $\SI{0.55}{\degreeCelsius}$, ahead of the purely additive (A) ($\SI{0.63}{\degreeCelsius}$) and additive informed (AI) ($\SI{0.68}{\degreeCelsius}$) variants. The gain of the free informed coupling we introduced over the standard additive UDE is particularly significant for long-term simulations, with RMSE value of $\SI{0.78}{\degreeCelsius}$ for (FI) UDE, compared to $\SI{1.53}{\degreeCelsius}$ and $\SI{1.20}{\degreeCelsius}$ for (A) UDE and (AI) UDE respectively. 

\subsection{Benchmarking with physical and purely data-driven models}

Hereafter we report only the best configuration per model type, i.e. UDE now refers to the free informed UDE (FI) with $\mathrm{snake}$ activation. We first focus on short-term forecasting, the objective the models were trained for.

The LSTM has the lowest training RMSE ($\SI{0.21}{\degreeCelsius}$, $53\,630$ parameters) but generalizes poorly (test $\SI{0.77}{\degreeCelsius}$).
The UDE achieves the best test RMSE ($\SI{0.55}{\degreeCelsius}$) with only $586$ parameters, ahead of GLM ($\SI{0.61}{\degreeCelsius}$) and NODE ($\SI{0.71}{\degreeCelsius}$), while MinPhy is weakest on test ($\SI{1.05}{\degreeCelsius}$) but a useful baseline for the gain from the neural augmentation.

The per-depth RMSE values (Figure~\ref{fig:7d_set_violin}) reveal contrasting behaviour across models.
On the test set, GLM and MinPhy perform best near the surface ($\SI{0.54}{\degreeCelsius}$ and $\SI{0.89}{\degreeCelsius}$ at $z=\SI{0.5}{\meter}$, respectively) but degrade with depth: GLM reaches $\SI{0.78}{\degreeCelsius}$ at $\SI{2.5}{\meter}$ and MinPhy rises sharply to $\SI{1.61}{\degreeCelsius}$ at $\SI{4.5}{\meter}$.
The UDE exhibits the opposite trend: its surface error ($\SI{0.72}{\degreeCelsius}$) is the highest among its own depths, while it steadily improves with depth down to $\SI{0.32}{\degreeCelsius}$ at $\SI{4.5}{\meter}$, the best score of any model at any depth on the test set.

The surface responds directly to the atmosphere, so air temperature alone is already a strong predictor and both purely data driven models reach comparable errors there; GLM, which resolves the full surface energy balance with additional forcings, performs the best. At depth the dynamics is slower, hence in principle simpler, but poorly described by the available physics: the diffusion--advection scheme of $\mathrm{MinPhy}$ (see Eq.~\eqref{eq:depth_temp}), with constant coefficients and a fixed $\SI{4}{\degreeCelsius}$ bottom boundary, is crude, and at Lake Créteil even GLM simulation results degrade near the bottom. Free to learn the residual dynamics (time-varying mixing, possible groundwater or sediment heat fluxes), the neural component of the UDE represents the bottom layer much better.
The bottom layer matters most for stratification, since $\Delta T = T_{\mathrm{w}}^{(0.5)} - T_{\mathrm{w}}^{(4.5)}$ is sensitive to errors at both extremes. Despite its higher surface error, the UDE attains the best short-term test $\Delta T$ RMSE ($\SI{0.70}{\degreeCelsius}$ vs $\SI{0.86}{\degreeCelsius}$ for GLM).

\subsection{Long term forecasting}
\label{sec:longrun}

The UDE and GLM share the best long-run RMSE (Figure~\ref{fig:Tw_d_longrun}; $\SI{0.78}{\degreeCelsius}$ for both, the UDE being marginally ahead on the third digit, Table~\ref{tab:results}). GLM was calibrated for long-term simulation on $66\%$ of the period and uses additional forcings, whereas the UDE was never trained for long horizons and is driven by air temperature alone. MinPhy ($\SI{1.93}{\degreeCelsius}$, degrading to $\SI{2.43}{\degreeCelsius}$ at the bottom versus $\SI{1.62}{\degreeCelsius}$ at the surface) again shows the gain from the neural augmentation. Both purely data-driven models extrapolate poorly: NODE reaches $\SI{2.80}{\degreeCelsius}$, while the autoregressive LSTM reaches $\SI{5.71}{\degreeCelsius}$ and loses the seasonal cycle from spring 2023 onwards.

As for short-term forecasting, the (FI) UDE best reproduces stratification over long horizons: its long-run $\Delta T$ RMSE is $\SI{0.79}{\degreeCelsius}$, well ahead of GLM ($\SI{1.22}{\degreeCelsius}$), NODE ($\SI{1.28}{\degreeCelsius}$), LSTM ($\SI{1.42}{\degreeCelsius}$) and MinPhy ($\SI{1.59}{\degreeCelsius}$). 
It also recovers most observed peaks and stays positive up to noise, which is physically consistent, whereas NODE produces negative values. For the same overall temperature error as GLM, the UDE therefore resolves the vertical gradient much better. Its main drawback is a tendency to overestimate stratification and to miss fully mixed summer conditions ($\Delta T \approx 0$).

\section{Discussion and Conclusion}
We introduced a Universal Differential Equation (UDE) for the short- and long-term prediction of lake thermal dynamics, coupling a minimal, air-temperature-driven physical model with small neural networks. To our knowledge, this is the first application of UDEs to limnology. On Lake Créteil's high-frequency timeseries, benchmarked against a pure Neural ODE, an LSTM, MinPhy and GLM, the UDE achieves the best 7-day test RMSE ($\SI{0.55}{\degreeCelsius}$) with only $586$ parameters, ahead of the $53\,630$-parameter LSTM ($\SI{0.77}{\degreeCelsius}$) and the pure NODE ($\SI{0.71}{\degreeCelsius}$), and it is especially accurate at depth ($\SI{0.32}{\degreeCelsius}$ at $\SI{4.5}{\meter}$). For long-term simulation it is on par with GLM, a complex model calibrated specifically for this task ($\SI{0.78}{\degreeCelsius}$ for both), and it best reproduces thermal stratification ($\Delta T$ RMSE $\SI{0.79}{}$ vs $\SI{1.22}{\degreeCelsius}$). The purely data-driven models, in contrast, diverge over long horizons: physical structure is essential for stable extrapolation. Yet MinPhy alone gives the worst 7-day test forecasts: even crude physics can efficiently guide a neural network.

The UDE also has practical advantages. It operates in continuous time, so it can be trained and applied at any resolution, even an irregular one, and it extends to additional state variables. Unlike GLM, it is trained by differentiable programming, without expert calibration. Compared with the LSTM, which needs a regular time step, embedding physical knowledge reduces the training data required, improves generalization and gives physically consistent predictions with $\sim 90$ times fewer parameters. Neural ODEs and UDEs are nonetheless delicate to train, despite their small size, and need dedicated strategies (growing intervals, multiple shooting, gradient matching) to avoid poor local minima \citep{2026_buckner_RecoveringComplexEcological, 2026_chesebro_ScientificMachineLearning}. Propagating gradients through the ODE solver also raises memory and stability issues \citep{2023_bolibar_UniversalDifferentialEquationsa, 2025_worsham_GuideNeuralOrdinary}. They also remain only partially interpretable, although symbolic regression on the learned network could help extract explicit equations as in \citet{2025_strouwen_ExperimentalDesignMissing, 2026_chesebro_ScientificMachineLearning}.

Methodologically, beyond the standard additive decomposition on which prior UDE applications rely, we feed the physical-model output as an explicit input to the neural network, so that the learned correction is conditioned on the current physical prediction. To our knowledge these informed couplings, together with the periodic $\mathrm{snake}$ activation \citep{ziyinNeuralNetworksFail2020}, have not been used before \citep{2022_hoge_ImprovingHydrologicModels, 2023_bolibar_UniversalDifferentialEquationsa, vermaClimODEClimateWeather2024, 2026_buckner_RecoveringComplexEcological, 2026_chesebro_ScientificMachineLearning}, and they are most useful precisely when the physical terms are approximate, as for our depth equation. Training still required a growing-interval strategy, and we selected the architecture by systematic search, since no standard procedure exists for UDEs. The closest hybrid approaches also model multi-depth lake temperature but rely on a full lake model and its meteorological forcing: the PGNN of \citet{2022_daw_PhysicsGuidedNeuralNetworksa} uses GLM outputs with a soft density--depth monotonicity loss, and \citet{2024_ladwig_ModularCompositionalLearning} replace the vertical diffusion of a 1D lake model by a neural network. Our UDE, in contrast, needs only air temperature, embeds physics directly in its equations, and predicts stratification better than GLM. Adding such a monotonicity term to the UDE loss is a promising extension.

The UDE is also parsimonious in its inputs, since it needs only air temperature. Existing approaches are far more demanding: GLM requires numerous meteorological forcings and lake characteristics, some deep-learning models many climate inputs, and image-based methods high-frequency imagery \citep{2019_hipsey_GeneralLakeModel, 2026_liu_PredictingLakeSurface, 2020_pyo_UsingConvolutionalNeural}. Because air temperature is widely available, the UDE should in principle be easier to train on other lakes, possibly via transfer learning or hypernetworks \citep{2024_chauhan_BriefReviewHypernetworks}, for instance those whose water temperature must be surveyed under the European Water Framework Directive \citep{2023_sharaf_long-term}.

Because it jointly predicts temperature at five depths, it directly resolves thermal stratification, a key driver of biogeochemical processes, phytoplankton and/or cyanobacterial blooms \citep{2025_xu_thermal_stratif, 2026_facey_short-term}, unlike most existing models that target a single variable at a single depth. Possible extensions include richer physical backbones and additional forcings (e.g. solar radiation, wind) to improve surface predictions, deep-learning training refinements and uncertainty quantification \citep{2023_bonnaffe_FastFittingNeural, 2026_buckner_RecoveringComplexEcological}. Most importantly, adding biogeochemical state variables (dissolved oxygen, chlorophyll-a, cyanobacteria) to the differential system so that neural terms learn hard-to-formulate interactions while known processes stay explicit, would enable bloom-risk forecasting.

\acknowledgments
The authors would like to thank Nicolas Jouvin and Hugo Gangloff for suggesting using the $\mathrm{snake}$ activation function. Lake Créteil is a long-term observation site supported by two national environmental observatories (OSU EFLUVE and SNO OBSERVIL).
This work has been realized with the support of ISDM-MESO-Platform at the University of Montpellier. All code was produced using the open-source Julia programming language \citep{2017_bezanson_JuliaFreshApproach}. The plots were made using \texttt{Makie.jl} \citep{2021_danisch_MakiejlFlexibleHighperformance}. The package \texttt{DrWatson.jl} \citep{Datseris2020} was used to manage all the different numerical experiments.
Generative Artiﬁcial Intelligence tools (AI) was used to correct grammatical errors and improve the clarity of text. It was also used to review the code used in this study. 

\contrib
D.M. conceived prototyped and supervised the study, performed the data preprocessing, conducted the final numerical experiments, results and figures, and wrote the manuscript.
M. L. S. coded the foundational elements of this project, and worked on the temperature surface model.
A. E. further developed the project and codebase while proposing and testing the model for temperature at different depths; his internship manuscript served as the first draft of the present manuscript.
C. C. proposed the physical model and provided supervision for the project and lake expertise as well as assistance with manuscript writing.
B. V-L. provided the data and contributed expertise on lake hydro/eco dynamics, and helped supervise the writing of the manuscript.
C. C. and B. V-L. provided the trained GLM model.

\conflict
None declared.

\data
Data and code will be made available in the [repository name when accepted] repository.

%
\printbibliography

\newpage
\appendix

\section{Notation}
\label{app:notation}
Table~\ref{table:nomenclature} gathers the notation used throughout the paper, while Table~\ref{table:models} summarizes the characteristics of the compared models.
\begin{table*}[ht!]
      \centering
      \begin{tabular}{|c|c|c|}
            \hline
            Name                      & description                                       & Unit   \\
            \hline
            $t$                       & time variable                                     & hours  \\
            $z$                       & lake water depth                                  & meters \\
            $\mathcal{D}_z$           & set of depths at which measurements are available & meters \\
            $T_{\mathrm{w}}^{(z)}(t)$ & water temperature at depth $z$ and time $t$       & °C     \\
            $T_a(t)$                  & air temperature at time $t$                       & °C     \\
            $u$                       & vector of variables of interest Eq.~\eqref{eq:u}  & °C     \\
            $d_u$                     & length of vector $u(t)$                           &        \\
            \hline
      \end{tabular}
      \caption{Nomenclature.}	\label{table:nomenclature}
\end{table*}

\begin{table*}[ht!]
      \begin{tabular}{|c|c|c|c|c|c|}
            \hline
            Acronym & Full name                             & type & References                                                                      & $g$   \\
            \hline
            MinPhy  & Minimal Physics model                 & P    & Eqs.~\eqref{eq:minphy0}-\eqref{eq:minphy}                                      & $T_a$ \\
            GLM     & General Lake Model                    & P    & Sec.~\ref{sec:glm}                                                             & (*)   \\
            LSTM    & Long Short-Term Memory                & D    & Sec.~\ref{sec:lstm}                                                            & $T_a$ \\
            NODE    & Neural Ordinary Differential Equation & D    & Eq.~\eqref{eq:nodedef}                                                         & $T_a$ \\
            UDE     & Universal Differential Equation       & H    & Eqs.~\eqref{eq:ude_additive}, \eqref{eq:ude_add_informed}, \eqref{eq:ude_free} & $T_a$ \\
            \hline
      \end{tabular}
      \caption{Models characteristics. For each model, the acronym, full name, type, equations number, and external forcings $g$ are given. For the type of model, P stands for "Physics-based models", D for "Data-driven models" and H for "Hybrid model". The forcings of GLM (*) are discussed in Section~\ref{sec:glm}.}
      \label{table:models}
\end{table*}

\section{Data description and preprocessing}
\label{sec:pretraitementdesdonnees}

The dataset contains 47 brief gaps (missing data periods shorter than 24 hours), for which meteorological forcing is interpolated using Akima splines. One longer gap is visible in Figure~\ref{fig:brute_temp} (shaded gray), spanning multiple consecutive days across all variables.
Note that the GLM model was calibrated in a separate study using test data from March 1 to October 1, 2024, which extends beyond our sensor failure cutoff (during this period only the functioning sensors were used).

Statistical models are very sensitive to outliers, which can significantly affect the quality of the results.
Therefore, it is essential to preprocess the data to mitigate the impact of these anomalies.
Both to eliminate these outliers and to reduce the frequency of the data, we apply a robust average per disjoint windows of \(\SI{1}{\hour}\) (4 measurements). Indeed over \(\SI{15}{\minute}\) windows, the system generally evolves very little.
However, it is important to note that the differential model that we will use is continuous in time, so it can be trained on data with any time step even irregular ones.
The General Lake Model (GLM) \citep{2019_hipsey_GeneralLakeModel}, that will be used as a baseline in this study requires a time step of \(\SI{1}{\hour}\) (or $\SI{24}{\hour}$).
The LSTM model, which is another baseline, requires a fixed time step for training and will also be trained on data with a \(\SI{1}{\hour}\) time step.
The robust average is obtained with a version of the \emph{median-of-means} (MoM) described in \citet{2023_minsker_UstatisticsGrowingOrder}.
A precise mathematical definition of the estimator can be found in Definition \ref{def:MoM}.
This class of estimators, also known as sub-Gaussian \citep{2016_devroye_SubGaussianMeanEstimators}, has good properties for mean estimation in the presence of extreme or corrupted data, unlike the empirical mean, which is very sensitive to such values.

Although water temperature is not the variable most prone to large outliers, this robust averaging/aggregation methodology is general enough to be applied to noisier and more measurement-error-prone variables such as chlorophyll, or longwave radiation. In our case, we also use it to aggregate the \(\SI{5}{\minute}\) meteorological data into hourly inputs required by GLM, in particular for longwave radiation which exhibits numerous aberrant values.

The air temperature that will be the only meteorological variable used in the differential models (MinPhy, NODE, UDE) is interpolated using Akima splines as provided in the Julia package \texttt{DataInterpolations.jl} \citep{Bhagavan2024}, as it is convenient for numerical ODE integration to have a continuous forcing function that makes it possible to use efficient numerical methods with non-constant time steps.

The Median of Mean (MoM) estimator is defined following \citet{2023_minsker_UstatisticsGrowingOrder} as the median of the means of all subsets of size \(k\) of the sample.
\begin{definition}[MoM estimator]
      \label{def:MoM}
      Let a sample \(X = \left\lbrace x_1, x_2, \ldots , x_n \right\rbrace\), the MoM estimator with parameter \(k \leqslant n\) is defined by:
      \begin{equation}
            \hat{\mu}_{\mathrm{MoM}, k} = \operatorname{Med}_{I\in P_k(n)} \left(\dfrac{1}{|I|}\sum_{i \in I} x_i\right),
      \end{equation}
      where \(P_k(n)\) denotes the set of subsets of size \(k\) of \([\![ 1, n ]\!]\), \(\operatorname{Med}\) the median of a sample, and \(|I|\) the cardinal of an ensemble $I$.
\end{definition}
This estimator is intractable for large sample size $n$. However, we used this estimator to aggregate the data from $\SI{15}{\minute}$ to $\SI{1}{\hour}$ by applying it on non-overlapping windows of size $n = 4$ with subset size $k = 2$, so that the size of $P_k(n)$ is only $6$.
This yields a more robust estimate against anomalies than the classical empirical mean.

\section{Detailed model formulations}
\label{app:modeldetails}

\subsection{Minimal Physics model (MinPhy)}
The surface-temperature equation Eq.~\eqref{eq:surface_temp} uses the dimensionless heat-exchange-layer function
\begin{equation}
      \mathrm{H}(\Delta_T, \varphi_4) :=
      \begin{cases}
            \exp\left(\frac{-\Delta_T}{\varphi_4}\right), & \text{if } \Delta_T > 0 \\
            1,                                            & \text{otherwise,}
      \end{cases}
      \label{eq:H}
\end{equation}
proportional to the depth of the surface layer where heat exchanges occur. \citet{toffolonPredictionSurfaceTemperature2014} demonstrated the generality of this model by applying it to 14 lakes with different morphologies, while \citet{zhuForecastingSurfaceWater2020} showed that it outperforms purely data-driven models, justifying our hybrid approach. \citet{piccolroazSimpleLumpedModel2013} presented four- and eight-parameter versions; we kept the four-parameter one, which requires only air temperature---easily accessible, robust to measurement errors, and forecastable---and performed comparably, keeping the reduced physical model as simple as possible.

In the depth temperature equation Eq.~\eqref{eq:depth_temp}, the surface temperature $T_{\mathrm{w}}^{(0.5)}$ acts as the upper boundary condition for $z=\SI{1.5}{\meter}$, whereas at $z=\SI{4.5}{\meter}$ we do not have access to deeper temperatures. Hence, different bottom boundary conditions could be considered:
\begin{enumerate}
      \item Fixing the bottom temperature at a constant value, for example $T_{\mathrm{w}}^{(5.5)}(t) = \SI{4}{\celsius}$, which corresponds to the temperature of maximum density for freshwater.
      \item Use a backward-difference scheme for this depth $\frac{\mathrm{d} T_{\mathrm{w}}^{(4.5)}(t)}{\mathrm{d} t} = A_{4.5} \frac{T_{\mathrm{w}}^{(4.5)}(t) - 2T_{\mathrm{w}}^{(3.5)}(t) + T_{\mathrm{w}}^{(2.5)}(t)}{(\Delta z)^2} - w_{4.5} \frac{T_{\mathrm{w}}^{(4.5)}(t) - T_{\mathrm{w}}^{(3.5)}(t)}{\Delta z}.$
\end{enumerate}
In practice, fixing $T_{5.5}(t) = \SI{4}{\celsius}$ provided the best results; learning the bottom boundary condition with a constant or periodic function \citep{2025_paz_AssessmentGroundwaterImpactb}, or a neural network, is left for future work to keep this baseline minimal.

\subsection{LSTM autoregressive formulation}
Long Short-Term Memory (LSTM) architecture \citep{1997_hochreiter_LongShortTermMemory}, a type of recurrent neural network (RNN), is widely used for time series forecasting. 
It often uses a sequence-to-sequence (seq2seq) formulation, in which a fixed-length input window is encoded and a fixed-length output sequence is decoded in one shot \citep{2024_lin_MultiModelMachineLearning}.
At daily resolution, a 7-day forecast horizon requires only 7 output steps—a manageable sequence length.
In our case the data are at hourly resolution, so a seq2seq model targeting a 7-day horizon would need to decode $24 \times 7 = 168$ steps at once, substantially increasing both model complexity and training difficulty.
Moreover, seq2seq models are optimized for a single fixed forecast horizon and cannot straightforwardly generalize to shorter or longer horizons.

To enable both short- and long-term forecasting with a single model, we instead adopt a fully autoregressive formulation.
At the first time step, the LSTM cell processes the observed water temperatures and air temperature to initialize its hidden state, but the output is set to the observed temperatures rather than predicted—a hard initial-condition constraint analogous to that imposed on the ODE-based models.
Autoregressive rollout then begins from $t+\Delta_t$: at each subsequent step, the previously predicted temperatures replace the observed ones while the air temperature remains provided from observations (or forecasts).
This design allows the model to roll out predictions over arbitrary horizons without requiring any future temperature observations, making it directly comparable to the other models.
The input at each step thus consists of $6$ features: the 5 temperatures $u$ (see Eq.~\eqref{eq:u}) and the air temperature $T_a$. The LSTM model considered in this paper thus writes:
\begin{align}
      u(t_0) & =u^{\mathrm{obs}}(t_0),                                        \\
      u(t_n) & =f_{\theta}^{(\mathrm{LSTM})}\left(u(t_{n-1}), T_a(t_n)\right)
\end{align}
where $u^{\mathrm{obs}}$ is the observed lake temperature, $t_n = t_0 + n\Delta_t$, and $f_{\theta}^{(\mathrm{LSTM})}$ is the RNN with LSTM architecture.
Here $\Delta_t = \SI{1}{\hour}$ is the time step.
A linear layer maps the hidden state to the 5 predicted temperatures.
We consider stacked LSTM architectures where the hidden state of layer $l$ feeds layer $l+1$, with all layers sharing the same hidden size.

\section{Training methodology}
\label{app:training}
This describes the training methodology for all models except the GLM model, that was calibrated in a separate study (see Section~\ref{sec:glm}).

\subsection{Data decomposition}
\label{sec:datadecomposition}

We split the dataset to have 80\% of the data for training, 10\% for validation and 10\% for testing. To respect causality, i.e., to ensure that the model is trained on past data and evaluated on future data, we split the data chronologically.
Figure~\ref{fig:brute_temp} illustrates the data decomposition. The training set covers the period from October 2022 to March 2024, the validation set from March 2024 to May 2024, and the test set from May 2024 to July 2024.
Each of these sets is divided into non overlapping segments of 7 days. Indeed, for operational forecasting, having a good forecast for the next week is particularly relevant for lake management and 7 day ahead air temperature forecasts are generally accurate enough.
The training data (divided into $N_W=67$ windows) is dominated by mixing conditions (47 windows, 70\%), occurring predominantly in winter (21 windows, from December to February), to a lower extent in spring (9 windows, from March to May) and autumn (16 windows, from September to November), and less frequently in summer (1 window, from June to August). Stratified conditions (20 windows, 30\%) appear in spring (5 windows), summer (12 windows), and autumn (3 windows); there is no window in winter.
The validation set (8 windows) is concentrated in spring, covering the transition between homogeneous (3 windows) and stratified regimes (5 windows).
The test set (9 windows) is only composed of stratified conditions (spring-summer), representing the most challenging periods for modeling due to thermal stratification and potential cyanobacterial blooms.

\subsection{Neural network architecture}
\label{subsec:NNarch}
For the neural network component of the NODE and UDE, all architectures with 1 or 2 hidden layers and number of neurons per layer in $\{1,\ldots,32\}$ were tested. We stopped testing larger architectures as they did not seem to provide improvements in performance—these choices are modest compared to architectures commonly used in deep learning, which often involve hundreds of layers and thousands of neurons. This is coherent with other studies on UDEs and NODEs \citep{2022_hoge_ImprovingHydrologicModels, 2023_bolibar_UniversalDifferentialEquationsa} that use similar modest architectures.
Three activation functions were tested: $\tanh$, $\mathrm{relu}$, and the $\mathrm{snake}$ function proposed by \citet{ziyinNeuralNetworksFail2020} and defined in \ref{app:snake}. The $\mathrm{snake}$ function is periodic, making it well suited for modeling seasonal time series, and has been successfully used with PINNs and Hamiltonian Neural Networks \citep{2022_mattheakis_HamiltonianNeuralNetworks}.

For the LSTM, we search over the hidden size $h^{\mathrm{LSTM}} \in \{1,\ldots,100\}$ and the number of stacked layers in $\{1, 2, 3\}$, yielding $100 \times 3 = 300$ models in total.
This architecture is similar in spirit to that of \citet{2024_lin_MultiModelMachineLearning} using three stacked LSTM layers of size $100$ followed by a dense layer, though we omit dropout regularization layers given that we systematically explore different model sizes.
The difference with the NODE and UDE parameter counts is shown in Table~\ref{tab:results}.

Note that, despite having a much larger number of parameters than the UDE and NODE models, the LSTM is faster to train.
For a one layer model with $h^{\mathrm{LSTM}}=65\times65$, it takes about $\simeq \SI{1000}{\second}$ while the UDEs and NODEs tested take about $\simeq \qtyrange{1000}{7000}{\second}$.
Training UDE and NODE requires computing gradients through the ODE solver, which is computationally intensive.
The neural network models were implemented using the \texttt{Lux.jl} library \citep{2025_pal_LuxExplicitParameterization}.
Most importantly, the LSTM training benefited from ahead-of-time MLIR and XLA compilation via \texttt{Reactant.jl} with \texttt{Enzyme.jl} \citep{NEURIPS2020_9332c513, 10.1145/3458817.3476165} for reverse-mode automatic differentiation. At the time of writing, this is not yet available for ODE-based training in the automatic differentiation library we used.
All computations and hyperparameter tuning were performed on the ISDM-MESO-Platform computing infrastructure at the University of Montpellier.

\subsection{$\mathrm{Snake}$ activation function}
\label{app:snake}
The $\operatorname{snake}$ activation function, introduced by \citet{ziyinNeuralNetworksFail2020} was designed to address the limitations of traditional activation functions in modeling periodic data. It is a periodic function of the form
\begin{equation}
      \operatorname{snake}_a(x) = x + \frac{\sin^2 (ax)}{a} = x + a x^2 \operatorname{sinc}(a x)^2,
\end{equation}
where \(a\) is a hyperparameter to be chosen or trained.
In our case, the $a$ was made a trainable parameter.
In practice, we had to use the second form of the function with \(\operatorname{sinc}(x)=\sin(x)/x\), which is numerically more stable for small values of \(a\).
\citet{ziyinNeuralNetworksFail2020} show empirically that using the $\mathrm{snake}$ function (instead of $\tanh$ or $\operatorname{relu}$), the neural network is able to better model periodic data, which we confirm in our experiments on the lake temperature time series.

\subsection{General training setup}
\label{subsec:methodedentrainement}

Unlike independent and identically distributed (i.i.d.) data found in image processing, temporal data cannot be shuffled to form batches.
As described in Section~\ref{sec:datadecomposition}, all models are trained and evaluated on disjoint 7-day windows of the time series.
For each window $i \in \{1,\ldots,N_W\}$, let $n_t = 24\times 7$ denote the number of time steps within each window, $Y^{(i)} \in \mathbb{R}^{d_u \times n_t}$ the matrix of observed temperatures (all depths jointly) and $\hat{U}^{(i)}(\theta) \in \mathbb{R}^{d_u \times n_t}$ the matrix of corresponding model predictions. The training loss $L(\theta)$ is the mean of MSE (Mean Square Error) across windows:
\begin{equation}
      \label{eq:loss}
      L(\theta) = \frac{1}{N_W} \sum_{i=1}^{N_W} \mathrm{MSE}\!\left(\hat{U}^{(i)}(\theta),\, Y^{(i)}\right),
      \quad \text{where} \quad
      \mathrm{MSE}(U,Y) = \frac{1}{d_u \, n_t} \sum_{z,j} \left( U_{z,j} - Y_{z,j}\right)^2,
\end{equation}
computed jointly over all $d_u=5$ depths and all $n_t$ time steps within the window.
The evaluation metric reported in Section~\ref{sec:results} is the mean RMSE (Root Mean Square Error):
\begin{equation}
      \label{eq:rmse}
      \overline{\mathrm{RMSE}} = \frac{1}{N_W} \sum_{i=1}^{N_W} \sqrt{\mathrm{MSE}\!\left(\hat{U}^{(i)}(\theta),\, Y^{(i)}\right)}.
\end{equation}

The models MinPhy, NODE, UDE, LSTM are optimized using the Adam optimizer \citep{kingmaAdamMethodStochastic2017}.
The learning rate $\eta$ is fixed during training and treated as a hyperparameter tested over $\eta \in \{0.01, 0.005, 0.001, 0.0005\}$.
Gradient clipping with a maximum norm of $1$ is applied at each step to prevent exploding gradients, and optimization is stopped early when the training loss has not improved for 10 consecutive iterations \citep{precheltEarlyStoppingWhen2000}.
For a given hyperparameter configuration, the best parameter set is selected as the one achieving the lowest mean RMSE on the validation windows, Eq.~\eqref{eq:rmse}.
The learning rate and architecture are then compared on the test set. Ideally this last comparison would use a further period, held out from the final evaluation. The record covers only nineteen months with a strong seasonal cycle, and the validation and test periods span contrasting regimes: the test period is fully stratified whereas the validation period is not. A clean four-way split was therefore not achievable, and alternatives such as rolling cross-validation did not give usable results on so short a record. The protocol used here is sufficient for the present proof of concept, but should be revisited on longer time series.

\subsection{Specificities of Neural ODE and UDE training}
\label{subsec:strategieglobale}

Training Neural ODEs and UDEs raises additional design choices beyond those common to all neural network models, because the loss is evaluated on trajectories obtained by integrating the ODE forward from an initial condition. In our work, these specific choices include:
\begin{enumerate}
      \item \textbf{Physical component}: model selection and coupling architecture with the neural network.
      \item \textbf{ODE solver}: algorithm and precision tolerances.
      \item \textbf{Training strategy}: how the $N_W$ windows are used during optimization.
      \item \textbf{Gradient computation}: method for differentiating through the ODE solver.
\end{enumerate}

The physical model MinPhy (Section~\ref{sec:minphy}) is first calibrated alone: we thus obtain a calibrated value $\varphi^{\star}$ of model parameter $\varphi$ that is kept frozen after. Subsequently, for UDEs, the neural network is added, as described in Section~\ref{sec:udess}. We do not perform simultaneous calibration of both components in order to ensure the physical model identifiability.

Guidance on training UDEs on real environmental time series is still limited, so we compared several strategies. We describe below the single shooting baseline and the growing intervals approach we retained. Multiple shooting \citep{turanMultipleShootingTraining2022} and gradient matching \citep{2026_buckner_RecoveringComplexEcological} were also tested in early experiments and did not improve on it.
State-space likelihoods \citep{2026_buckner_RecoveringComplexEcological} and Bayesian approaches \citep{2020_dandekar_BayesianNeuralOrdinary, 2023_bonnaffe_FastFittingNeural}, developed for ecological time series with uncertainty, are a promising direction for future work.

\paragraph*{Single Shooting.} The most straightforward approach is to optimize all $N_W$ windows simultaneously:
\begin{equation}
      \theta^{\star} = \arg\min_{\theta} L(\theta).
\end{equation}
This is simple to implement but can be inefficient for learning complex dynamics, particularly those involving oscillations \citep{turanMultipleShootingTraining2022}.

\paragraph*{Growing Intervals.} The growing intervals approach \citep{2023_baty_SolvingStiffOrdinary} progressively extends the training horizon by optimizing over an increasing number of windows.
Given an increasing sequence $1 \leq N_{W,1} < \ldots < N_{W,K} = N_W$ of $K>1$ stages, the parameters are optimized sequentially:
\begin{equation}
      \theta_m = \arg\min_\theta \frac{1}{N_{W,k}} \sum_{i=1}^{N_{W,k}} \mathrm{MSE}\!\left(\hat{U}^{(i)}(\theta),\, Y^{(i)}\right),
\end{equation}
initializing at $\theta_{k-1}$ for each stage $k = 1,\ldots,K$. The final value of parameter $\theta$ is thus given by $\theta^{\star}=\theta_K$. Empirically, this approach provides better results than single shooting but is more costly. In practice, we use successive (rounded) $20\%, 40\%, 60\%, 80\%, 100\%$ of the total windows with $2000$ iterations at each stage.

\paragraph*{Gradient computation.} Backpropagating through the ODE solver requires computing derivatives of the loss with respect to model parameters \citep{2021_kim_StiffNeuralOrdinary, 2023_bolibar_UniversalDifferentialEquationsa}. \citet{2025_sapienza_DifferentiableProgrammingDifferential} review two main approaches. The \emph{adjoint method} \citep{chenNeuralOrdinaryDifferential2018} solves a backward ODE and is memory-efficient, but can suffer from numerical instability. \emph{Automatic differentiation} through a differentiable ODE solver is more memory-intensive but offers better numerical accuracy \citep{rackauckasDiffEqFluxjlJuliaLibrary2019}. We adopt the latter: gradients are computed using forward-mode automatic differentiation (\texttt{ForwardDiff.jl} \citep{2016_revels_ForwardModeAutomaticDifferentiation}) through an adaptive-step ODE solver \texttt{AutoTsit5(Rosenbrock23())} \citep{2017_rackauckas_DifferentialEquationsjlPerformantFeatureRich} with absolute and relative tolerances of $10^{-6}$ and $10^{-4}$, respectively, as implemented in the SciML ecosystem \citep{rackauckasDiffEqFluxjlJuliaLibrary2019}.

\end{document}